\pdfoutput=1
\documentclass[10pt,twocolumn]{article}
\usepackage{splatadam_arxiv}
\usetikzlibrary{arrows.meta}

\preprinttag{arXiv Preprint}
\paperdate{December 2026}
\runningtitle{\method{}: Zero-Drift Sparse Optimization for Large-Scale Gaussian Splatting}
\papertitle{\method{}: Zero-Drift Sparse Optimization\\for Large-Scale Gaussian Splatting}

\paperauthors{%
Yi~Bao$^{1,2,3,4,\ast}$,\enspace
Ao~Chen$^{1}$,\enspace
Han~Wang$^{5,6}$,\enspace
Qingpeng~Wang$^{2,3,4}$,\enspace
Yizhou~Lan$^{2,3,4}$,\enspace
Mingyang~Yuan$^{1}$,\enspace
Xianzhi~Ma$^{1}$,\enspace
Zhou~Huang$^{2,3,4,\ast}$%
}
\paperaffils{%
\scriptsize
$^{1}$Institute of Space Earth Science, Nanjing University, Suzhou, China\\
$^{2}$Institute of Remote Sensing and Geographic Information System, School of Earth and Space Sciences, Peking University, Beijing, 100871, China\\
$^{3}$Beijing Key Laboratory of Spatio-temporal Perception and Urban Resilience, Peking University, Beijing, 100871, China\\
$^{4}$Engineering Research Center of Earth Observation and Spatiotemporal Intelligence, Ministry of Education, Beijing, 100871, China\\
$^{5}$Faculty of Architecture, The University of Hong Kong, Hong Kong SAR, China\\
$^{6}$Nicholas School of the Environment, Duke University, Durham, NC, USA%
}
\papermeta{%
$^{\ast}$Corresponding authors: \href{mailto:baoyi@nju.edu.cn}{\texttt{baoyi@nju.edu.cn}}, \href{mailto:huangzhou@pku.edu.cn}{\texttt{huangzhou@pku.edu.cn}}%
\hfill\href{https://github.com/SplatAdam/SplatAdam}{\textbf{Project page}\enspace\texttt{github.com/SplatAdam/SplatAdam}}%
}
\hypersetup{
  pdftitle={SplatAdam: Zero-Drift Sparse Optimization for Large-Scale Gaussian Splatting},
  pdfauthor={Yi Bao, Ao Chen, Han Wang, Qingpeng Wang, Yizhou Lan, Mingyang Yuan, Xianzhi Ma, Zhou Huang}
}

\begin{document}

\twocolumn[{%
\makeheader

\begin{abstractcard}
A Gaussian with zero gradient can still move under Adam because its momentum persists.
This motion complicates sparse optimization in Gaussian splatting, where the renderer needs the geometry to decide which Gaussians are visible.
We introduce \textbf{\method{}}, which represents each geometric parameter by the value it would approach if all future gradients vanished.
In these \emph{equilibrium coordinates}, the renderer can test visibility without updating inactive geometry.
Rendering from the new coordinates changes the gradients seen during training.
We retain dense Adam for opacity to avoid premature pruning after resets and update spherical harmonic coefficients using only second moments.
On SMBU (15 million surfels, compact gradients), \method{} FP32 achieved a $3.30\times$ end-to-end training speedup over chunked dense Adam and improved PSNR by 0.133\,dB.
On Pinggu (1.18\% mean visibility), \method{}+SHrank matched fused dense Adam's PSNR with $12.0\times$ faster optimizer steps, 79.7\% less optimizer state and 28.2\% lower peak allocated GPU memory.
\end{abstractcard}

\centering
% The photograph is the unannotated SMBU panel embedded in figures/teaser.pdf.
% All ellipses are schematic. The horizontal scales in (b,c) use the same normalized
% positions (x_1-x_t)/(x_1-z_1) for steps 1..6 of the Appendix A.2 example.
\begingroup
\definecolor{splatslate}{HTML}{566881}%
\definecolor{splatwarm}{HTML}{D45137}%
\definecolor{splatblue}{HTML}{0075AC}%
\definecolor{splatgold}{HTML}{FFC43D}%
\definecolor{lensblue}{HTML}{D8F0F7}%
\definecolor{cloudpaper}{HTML}{EDF2F3}%
\definecolor{cloudgreen}{HTML}{659A8F}%
\definecolor{cloudsand}{HTML}{C6A57C}%
\definecolor{cloudslate}{HTML}{778E9C}%

% A soft elliptical footprint with one contour and a white centre mark.
\newcommand{\footprint}[3]{%
  \begin{scope}[shift={(#1,#2)},rotate=25]
    \foreach \radius/\alpha in {12/.04,11/.06,10/.09,9/.13,8/.18,7/.23,6/.29,5/.35,4/.43,3/.52,2/.64}{
      \fill[#3,opacity=\alpha] (0,0) ellipse [x radius=\radius pt,y radius=.59*\radius pt];
    }%
    \draw[#3,line width=.55pt] (0,0) ellipse (9.2pt and 5.6pt);
    \fill[white] (0,0) circle (1.2pt);
  \end{scope}}%
\newcommand{\ghostprint}[3]{%
  \begin{scope}[shift={(#1,#2)},rotate=25]
    \fill[splatwarm,opacity=#3] (0,0) ellipse (9.2pt and 5.6pt);
    \draw[splatwarm,opacity=.48,line width=.45pt] (0,0) ellipse (9.2pt and 5.6pt);
  \end{scope}}%
\begin{tikzpicture}[x=1pt,y=1pt,line join=round,line cap=round,
    every node/.style={font=\sffamily\footnotesize,text=ink,inner sep=0pt},
    heading/.style={anchor=west,font=\sffamily\bfseries\small},
    methodname/.style={anchor=west,font=\sffamily\bfseries\footnotesize},
    detail/.style={anchor=west,text=muted,font=\sffamily\fontsize{7.1}{8}\selectfont},
    motion/.style={-{Stealth[length=4.5pt,width=3.7pt]},line width=1.05pt}]
  \node[heading] at (0,121) {(a) Last observation};
  \node[heading] at (172,121) {(b) Between observations ($g_t=0$)};
  \node[heading] at (379,121) {(c) Next camera view};

  % A real scene for context. The loupe illustrates primitives on a roof.
  \node[anchor=south west] at (0,6) {\includegraphics[width=153pt]{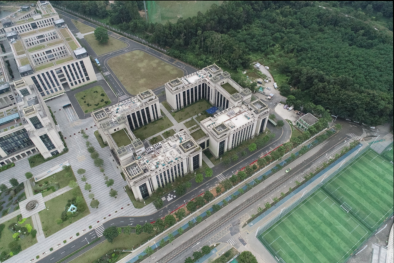}};
  \fill[ink,opacity=.78] (0,94) rectangle (36,108);
  \node[text=white,font=\sffamily\bfseries\footnotesize] at (18,101) {SMBU};
  \draw[white,line width=.9pt] (61.5,53.2) -- (119,65) (62,43) -- (115,12);
  \draw[ink,opacity=.5,line width=2.1pt] (58,48) circle (6.1pt);
  \draw[splatgold,line width=1.3pt] (58,48) circle (6.1pt);
  \fill[splatgold] (58,48) circle (1.25pt);
  \begin{scope}[shift={(126pt,39pt)}]
    \fill[ink,opacity=.2] (1,-1) circle (29pt);
    \begin{scope}
      \clip (0,0) circle (28pt);
      \fill[cloudpaper] (-29,-29) rectangle (29,29);
      \begin{scope}[rotate=26]
        \foreach \y/\paint in {-26/cloudgreen,-19/cloudgreen,-12/cloudslate,-5/cloudslate,2/cloudsand,9/cloudsand,16/cloudslate,23/cloudslate}{
          \foreach \x in {-30,-19,-8,3,14,25}{
            \pgfmathsetmacro{\xx}{\x+2.5*sin(5*\x+13*\y)}
            \pgfmathsetmacro{\yy}{\y+1.7*cos(11*\x-7*\y)}
            \begin{scope}[shift={(\xx,\yy)},rotate={15*sin(\x*10+\y*7)}]
              \fill[\paint,opacity=.32] (0,0) ellipse (9pt and 4.5pt);
              \fill[\paint,opacity=.6] (0,0) ellipse (6.5pt and 3pt);
            \end{scope}
          }
        }
      \end{scope}
      \begin{scope}[rotate=25]
        \fill[ink,opacity=.46] (0,0) ellipse (12pt and 7.6pt);
        \filldraw[fill=splatgold,draw=white,line width=1pt] (0,0) ellipse (10.8pt and 6.6pt);
        \fill[ink] (0,0) circle (1.4pt);
      \end{scope}
    \end{scope}
    \draw[white,line width=2pt] (0,0) circle (28pt);
  \end{scope}

  % Three alternative positions along one spatial axis. Only the red trail
  % corresponds to intermediate writes during the zero-gradient interval.
  \begin{scope}[shift={(172pt,0pt)}]
    \draw[rulegray,line width=.45pt] (0,75) -- (195,75) (0,40) -- (195,40);
    \draw[rulegray,densely dashed] (69,103) -- (69,10);
    \node[methodname,text=splatslate] at (0,96) {Skip updates};
    \node[detail] at (0,85) {No motion};
    \node[methodname,text=splatwarm] at (0,61) {Dense Adam};
    \node[detail] at (0,50) {Move every step};
    \node[methodname,text=cobalt] at (0,26) {\method{}};
    \node[detail] at (0,15) {Shift once at $a$};
    \foreach \y in {91,56,21} \draw[rulegray,line width=.45pt] (58,\y) -- (193,\y);
    \footprint{69}{91}{splatslate}
    \node[anchor=west,fill=white,inner sep=2pt] at (82,91) {Last position $x_a$};
    \ghostprint{69}{56}{.04}
    \ghostprint{86.59}{56}{.09}
    \ghostprint{100.20}{56}{.15}
    \ghostprint{111.34}{56}{.19}
    \ghostprint{120.75}{56}{.26}
    \draw[motion,splatwarm] (69,56) -- (118,56);
    \footprint{128.87}{56}{splatwarm}
    \node[text=splatwarm] at (128.87,44.5) {$x_b$};
    \draw[splatblue!65,line width=.65pt,dash pattern=on 1.3pt off 1.7pt] (182,55) -- (182,30);
    \draw[motion,splatwarm,dash pattern=on 2pt off 1.8pt,line width=.8pt] (139,56) -- (181,56);
    \draw[splatblue,line width=.7pt,fill=white] (182,56) circle (1.6pt);
    \node[text=splatwarm] at (160,66.5) {Remaining $d_b$};
    \draw[splatslate,dashed,rotate around={25:(69,21)},line width=.6pt] (69,21) ellipse (9.2pt and 5.6pt);
    \draw[motion,splatblue,line width=1.3pt] (80,21) -- (170,21);
    \node[text=cobalt] at (125,30) {Full displacement $d_a$};
    \footprint{182}{21}{splatblue}
    \node[text=cobalt] at (172,6) {$z_a=z_b$};
  \end{scope}

  % A cross-section at the same depth for the three alternative centres.
  \draw[rulegray] (373,6) -- (373,108);
  \begin{scope}[shift={(379pt,0pt)}]
    \fill[lensblue] (104,17) -- (72,93) -- (136,93) -- cycle;
    \draw[cerulean!65,line width=.7pt] (72,93) -- (104,17) -- (136,93);
    \draw[cerulean!50,dash pattern=on 2pt off 2pt] (104,23) -- (104,93);
    \draw[muted!55,densely dashed] (0,75) -- (135,75);
    \draw[cerulean!60,line width=.63pt] (94,40) -- (114,40);
    \draw[splatblue,line width=2.2pt] (100.4,40) -- (107.6,40);
    \draw[muted!80,line width=.5pt] (78,40) -- (92,40);
    \node[anchor=east,text=muted] at (74,40) {Image plane};
    \footprint{12}{75}{splatslate}
    \footprint{60.74}{75}{splatwarm}
    \footprint{104}{75}{splatblue}
    \node[text=splatslate] at (12,90) {$x_a$};
    \node[text=splatwarm] at (60.74,90) {$x_b$};
    \node[text=cobalt] at (104,90) {$z_b$};
    \draw[splatslate!60,line width=.45pt] (3,96) -- (3,98) -- (69,98) -- (69,96);
    \node[text=splatslate,font=\sffamily\bfseries\footnotesize] at (36,105) {Outside};
    \node[text=cobalt,font=\sffamily\bfseries\footnotesize] at (104,105) {Inside};
    \draw[splatblue!60,densely dotted] (104,65) -- (104,42);
    % Pinhole camera with a stepped lens and body, looking up the page.
    \fill[ink,rounded corners=1.1pt] (92,7) rectangle (116,18);
    \fill[splatslate] (94,18) rectangle (98,20);
    \fill[muted] (98,9) rectangle (114,12);
    \fill[ink] (99,18) -- (98,24) -- (110,24) -- (109,18) -- cycle;
    \fill[cerulean] (98,24) rectangle (110,25);
    \fill[white] (95,14.5) circle (.9pt);
    \node[anchor=east] at (85,14) {Camera at $b+1$};
  \end{scope}
\end{tikzpicture}%
\endgroup
\par
\captionsetup{hypcap=false}

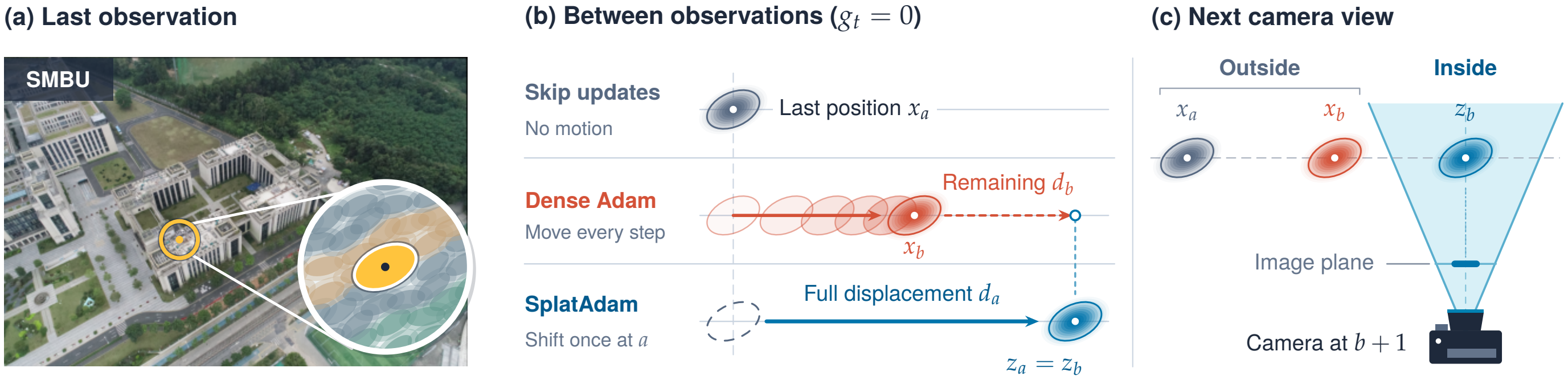
\captionof{figure}{\textbf{One Gaussian, three possible positions.}
(a)~An SMBU image with a schematic close-up at step $a$.
(b)~With zero gradients from steps $a+1$ to $b$, dense Adam moves from $x_a$ to $x_b$. The dashed arrow shows the remaining motion $d_b$. \method{} stores the predicted endpoint at step $a$, so $z_a=x_a+d_a=x_b+d_b=z_b$.
(c)~In this example only the equilibrium position lies inside the next camera frustum.}
\label{fig:trajectory}\par\vspace{2pt}
}]

\section{Introduction}
\label{sec:intro}

A single camera sees only a fraction of a large 3D scene. On the $0.93\,\mathrm{km}^2$ SMBU campus~\cite{xiong2024gauuscenev2}, just 5--20\% of the Gaussians lie inside a typical camera frustum, and occlusion hides another 15--30\% of those. Can the optimizer do work in proportion to the number of Gaussians that contribute to the image?

The renderer needs each Gaussian's geometry to test visibility. A sparse optimizer, in turn, relies on visibility to decide which Gaussians to update. Even with zero gradient, Adam's momentum can move, rotate or resize a Gaussian~\cite{kingma2015adam}. A visibility test using stale geometry can miss a Gaussian that has moved into view. Updating every Gaussian before the test would defeat the purpose of sparse optimization.

\paragraph{Which coordinate should the renderer read?}
At step $a$ in Fig.~\ref{fig:trajectory}a, the Adam moments and learning-rate schedule determine how far the Gaussian would move if all future gradients vanished. We add this displacement $d_a$ to its position $x_a$ and store the endpoint $z_a=x_a+d_a$.

While gradients remain zero, each step of dense Adam moves the center and shortens the remaining displacement by the same amount. At step $b$, the sum $x_b+d_b$ still equals $z_a$ (Fig.~\ref{fig:trajectory}b). We call this invariant sum the \emph{equilibrium coordinate}.

The renderer can read this coordinate directly. In Fig.~\ref{fig:trajectory}c, only the predicted endpoint lies inside the next camera frustum. Rendering from that endpoint lets the Gaussian receive a new gradient. Another viewpoint could reverse the outcome, so the choice of coordinate can change the training trajectory.

We use this observation to develop \method{} for 3D and 2D Gaussian splatting~\cite{kerbl20233dgs,huang20242dgs}. Our contributions are threefold.
\begin{itemize}[leftmargin=1.2em,itemsep=1.5pt,topsep=2pt]
\item We derive a geometry update that touches only the $M$ active rows once their indices are known. We prove zero drift between observations and establish when the final coordinates agree with dense Adam for prescribed gradients.
\item We show why the same prediction can push opacity below the pruning threshold in one step after a reset. We keep opacity dense and update appearance sparsely with per-coefficient or pooled second moments~\cite{goel2026shrank}.
\item We evaluate reconstruction quality on 15 scenes. In an optimizer benchmark with 40M Gaussians, reducing the active fraction from 15\% to 3.75\% increases the speedup of \method{}+SHrank over our PyTorch implementation of SHrank from $1.44\times$ to $3.27\times$.
\end{itemize}

\section{Related Work}
\label{sec:related}

\paragraph{Skipping inactive rows.}
In 3DGS and 2DGS, the original training pipelines apply Adam to every primitive~\cite{kerbl20233dgs,huang20242dgs}. SelectiveAdam in Taming 3DGS and \texttt{gsplat}~\cite{mallick2024taming,ye2025gsplat} updates only visible rows. During $K$ inactive steps, it holds the second moment at $v$. Dense Adam would decay it to $\beta_2^K v$, changing the scale of the next update~\cite{ding2026decouple}. AdamW-GS~\cite{ding2026decouple} periodically resets optimizer state. Frugal-GS~\cite{jeong2026frugalgs} reorders images and updates opacity and appearance sparsely while keeping geometry dense. When a Gaussian becomes active again, \method{} applies the accumulated decay to both geometric moments.

\paragraph{Deferring updates until rendering.}
GS-Scale~\cite{lee2026gsscale} offloads weights to the host and restores them using closed-form decay and lookup tables for bounded delays. HiGS~\cite{pajak2026higs} uses suffix sums to remove the delay bound and restores spherical harmonic (SH) coefficients in groups of 32 Gaussians. Both systems update geometry densely. A renderer can recover colors after it identifies visible Gaussians, but it needs centers, scales and orientations to perform the visibility test itself. Equilibrium coordinates let the renderer use the stored geometry throughout an inactive interval.

\paragraph{Reducing optimizer state.}
Adafactor~\cite{shazeer2018adafactor} factorizes second moments for matrices, and 8-bit Adam~\cite{dettmers2022bit8} quantizes optimizer state. HiGS combines reduced-precision parameters with stochastic rounding of BF16 moments~\cite{gupta2015deep,pajak2026higs}. For degree-3 SH, SHrank~\cite{goel2026shrank} exploits the structure of single-view gradients to replace 48 first and 48 second moments with one second moment per Gaussian. SHrank still updates geometry densely. Our \method{}+SHrank variant uses the same pooling rule, updates geometry in equilibrium coordinates and defers decay of the pooled moment until the next active step.

\paragraph{Scaling scene reconstruction.}
VastGaussian~\cite{lin2024vastgaussian}, CityGaussian~\cite{liu2024citygaussian} and CityGaussianV2~\cite{liu2025citygaussianv2} divide large scenes into blocks. 3DGS-MCMC~\cite{kheradmand2024mcmc} controls the number of primitives. We train the entire scene on one GPU to measure how the choice of optimizer affects the number of primitives that fit in memory.

\section{Method}
\label{sec:method}
\newtheorem{proposition}{Proposition}
\begin{figure*}[t]
\centering
\includegraphics[width=0.96\textwidth]{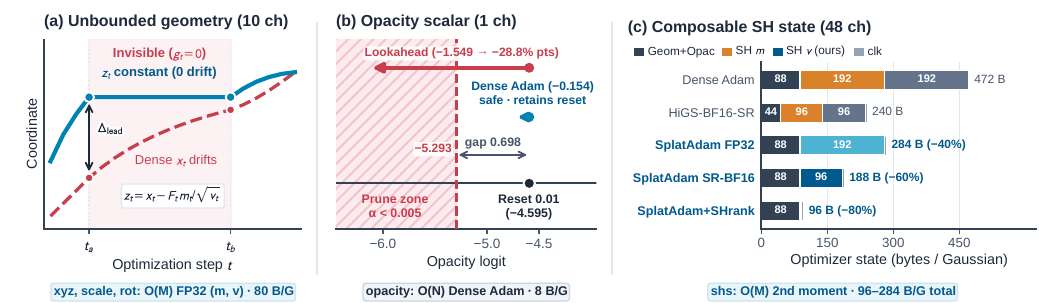}
\caption{\textbf{Three update rules for a degree-3 Gaussian.}
(a)~The ten geometric parameters stay fixed in equilibrium coordinates between observations.
(b)~For a positive gradient just after an opacity reset, a lookahead step of $-1.549$ crosses the pruning threshold. Dense Adam moves the logit by $-0.154$.
(c)~The choice of SH second moments determines total state per Gaussian. Per-coefficient moments require $284$ bytes in FP32 or $188$ bytes with stochastic BF16 rounding. Pooling them as in SHrank~\cite{goel2026shrank} reduces the total to $96$ bytes.}
\label{fig:arch}
\end{figure*}

Geometry determines visibility, opacity affects pruning, and appearance accounts for most of the optimizer state. We derive a separate update for each group (Fig.~\ref{fig:arch}).

\subsection{Why a zero gradient still moves geometry}
\label{sec:decomp}

A degree-3 Gaussian in 3DGS has 59 parameters~\cite{kerbl20233dgs}. Ten describe geometry (three for position, three for scale and four for rotation), one controls opacity, and 48 encode color through SH. Dense Adam stores two FP32 moments per parameter, or $472$ bytes per Gaussian. For a geometric coordinate $x$ with gradient $g_t$ and learning rate $\eta_t$, Adam~\cite{kingma2015adam} computes
\begin{equation}
\begin{aligned}
m_t &= \beta_1 m_{t-1} + (1-\beta_1) g_t, \\
v_t &= \beta_2 v_{t-1} + (1-\beta_2) g_t^2,
\end{aligned}
\label{eq:adam_mv}
\end{equation}
\begin{equation}
x_t=x_{t-1}-\eta_t b_t\frac{m_t}{\sqrt{v_t}+\epsilon_t},
\qquad b_t=\frac{\sqrt{1-\beta_2^t}}{1-\beta_1^t},
\label{eq:adam_step}
\end{equation}
where $\epsilon_t=\epsilon\sqrt{1-\beta_2^t}$. We use $\beta_1=0.9$ and $\beta_2=0.999$. If the next $\Delta$ gradients after step $a$ vanish, the moments decay at different rates,
\begin{equation}
m_{a+\Delta}=\beta_1^\Delta m_a,\qquad
v_{a+\Delta}=\beta_2^\Delta v_a.
\label{eq:dark_decay}
\end{equation}
Set $\epsilon=0$ and write $q_t=m_t/\sqrt{v_t}$, with $q_t=0$ when both moments vanish. Then $q_{a+\Delta}=r^\Delta q_a$ with $r=\beta_1/\sqrt{\beta_2}\approx0.90045$. Given the learning-rate schedule, $q_a$ determines every subsequent displacement until the next nonzero gradient.

\subsection{Equilibrium coordinates}
\label{sec:zgeom}

\paragraph{Predicting the endpoint.}
Summing the displacements under zero gradients through step $T$ gives $d_t=-F_t q_t$ (Fig.~\ref{fig:trajectory}b), where $F_t=\sum_{s=t+1}^T r^{s-t}\eta_s b_s$. All coordinates on the same schedule share $F_t$. We compute these factors in $O(T)$ time using the backward recurrence
\begin{equation}
F_T=0,\qquad F_{t-1}=r(\eta_t b_t+F_t).
\label{eq:potential}
\end{equation}
The renderer reads the predicted endpoint
\begin{equation}
z_t=x_t-F_t q_t.
\label{eq:zcoord}
\end{equation}
For both propositions, consider one unconstrained parameter with no resets, exact arithmetic and $\epsilon=0$.

\begin{proposition}[Zero drift]\label{prop:drift}
Under the recurrence in Eq.~\eqref{eq:potential}, $g_t=0$ implies $z_t=z_{t-1}$ for any choice of $F_T$.
\end{proposition}
\noindent\emph{Proof.} A zero gradient gives $q_t=rq_{t-1}$. Substituting into Eqs.~\eqref{eq:adam_step} and~\eqref{eq:zcoord} yields
\begin{equation}
\begin{aligned}
z_t &= x_{t-1}-(\eta_t b_t+F_t)r q_{t-1}\\
    &= x_{t-1}-F_{t-1}q_{t-1}=z_{t-1}.
\end{aligned}
\label{eq:zerodrift}
\end{equation}
Thus the renderer can reuse the stored coordinate throughout any interval of zero gradients.

\begin{proposition}[Endpoint agreement]\label{prop:endpoint}
Let \method{} and dense Adam start at the same coordinate with zero moments and follow the same prescribed gradients and learning rates. If $F_T=0$, then $z_T=x_T$.
\end{proposition}
\noindent\emph{Proof.} The prescribed gradients give both updates the same moments. At $T$, Eq.~\eqref{eq:zcoord} gives $z_T-x_T=-F_Tq_T=0$.

In training, rendering from $z_{t-1}$ can change visibility and hence the next gradient (Fig.~\ref{fig:trajectory}c). The two trajectories can then end at different coordinates even when $F_T=0$ (Appendix~\ref{sec:supp_math}).

\subsection{Updating only active geometry}
\label{sec:active}

At step $t$, we render from $z$ and backpropagate. The active set consists of the renderer's candidate rows after optional occlusion filtering (Sec.~\ref{sec:ablation}). For a row last updated at step $a$, we decay its moments over the $\Delta=t-1-a$ skipped steps,
\begin{equation}
\tilde m=\beta_1^\Delta m_a,\qquad
\tilde v=\beta_2^\Delta v_a,
\label{eq:catchup}
\end{equation}
then incorporate $g_t$ using Eq.~\eqref{eq:adam_mv}. Proposition~\ref{prop:drift} gives $z_{t-1}=z_a$. Substituting Eq.~\eqref{eq:zcoord} into the Adam step gives
\begin{equation}
z_t=z_a-(\eta_t b_t+F_t)
\left(\frac{m_t}{\sqrt{v_t}}-r\frac{\tilde m}{\sqrt{\tilde v}}\right).
\label{eq:zstep}
\end{equation}
The parenthesized difference measures how much the new gradient changes the predicted normalized moment. We store $z_t,m_t,v_t$ and the timestamp $t$ for active rows only. We never need a dense copy of $x$.

\paragraph{Training configuration.}
For numerical stability, we add $\epsilon=10^{-15}$ to both denominators in Eq.~\eqref{eq:zstep}. Skipped rows stay fixed by construction. For an explicitly processed zero gradient, the cancellation in Eq.~\eqref{eq:zerodrift} can be approximate. We also extend the constant or exponential learning-rate schedule beyond $T$ using an infinite-horizon tail (Appendix~\ref{sec:supp_math}). This preserves the recurrence but generally gives $F_T\ne0$. We evaluate the stored geometry directly, so Proposition~\ref{prop:endpoint} does not guarantee agreement with dense Adam in these runs.

\paragraph{Cost.}
Given $M$ active indices among $N$ primitives, updating geometry and SH takes $O(M)$ time. The visibility scan and the opacity update still take $O(N)$ time. The original rasterizer also allocates dense gradients.

\subsection{Why opacity stays dense}
\label{sec:opacity}

Every 3,000 steps, 3DGS caps opacity at $0.01$ and clears both opacity moments while preserving the global step count. The logit at the cap is $-4.595$, only $0.698$ above the pruning threshold at opacity $0.005$ (logit $-5.293$).

Consider a primitive at the cap with a positive gradient at step $t=3{,}001$ and zero gradients thereafter. Ignoring $\epsilon$, its first normalized moment is $(1-\beta_1)/\sqrt{1-\beta_2}=3.162$. At $\eta_\alpha=0.05$, dense Adam lowers the logit by $0.154$ on the first step. It crosses the threshold on the sixth update, leaving time for later observations to change the outcome.

\begin{figure*}[t]
\centering
\includegraphics[width=0.95\textwidth]{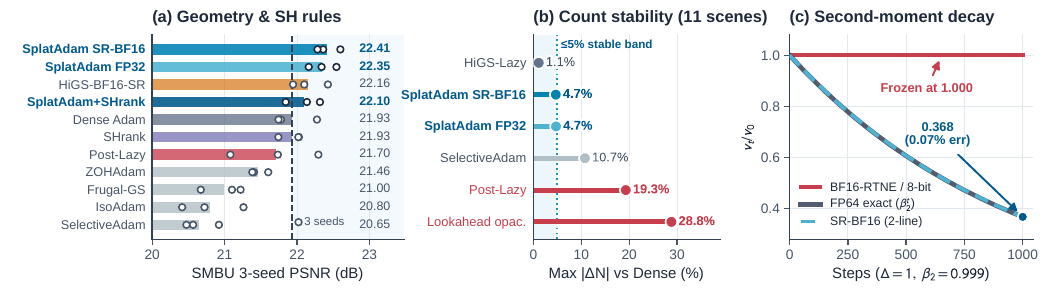}
\caption{\textbf{Effects of the three update rules.}
(a)~PSNR on SMBU for three seeds per method. (b)~Maximum absolute difference in primitive count relative to dense Adam. Updating opacity in equilibrium coordinates reduced the count by $28.8\%$ on \texttt{train}. Deferring geometry updates until after backpropagation increased counts by up to $19.3\%$. With equilibrium geometry and dense opacity, the largest difference was $4.7\%$. (c)~Decay from $v=1$ with $\beta_2=0.999$. After 1,000 steps, the stochastic rounding result was within $0.07\%$ of the FP64 reference in this test.}
\label{fig:mechanisms}
\end{figure*}

Applying Eq.~\eqref{eq:zstep} to opacity would advance the entire displacement at once. With $\phi_t=b_t+F_t/\eta_\alpha\approx9.795$, the first update is
\begin{equation}
\Delta z=-\eta_\alpha\phi_t\frac{1-\beta_1}{\sqrt{1-\beta_2}}
\approx -1.549.
\label{eq:opac_cliff}
\end{equation}
Even at $\eta_\alpha=0.025$, the magnitude is $0.774$, enough to cross the threshold in one step. Dense Adam would take 23 updates. In training, the timing of the next pruning check determines whether a primitive is removed. Applying the equilibrium update to opacity reduced the final count by $28.8\%$ on \texttt{train} (Fig.~\ref{fig:mechanisms}b). We retain dense Adam for this scalar at a cost of $8$ bytes per Gaussian.

\subsection{Sparse appearance updates}
\label{sec:sh}

SH coefficients account for 48 of the 59 parameters. Following SHrank~\cite{goel2026shrank}, we remove their first moments, saving $192$ bytes per Gaussian. With no momentum, a zero gradient leaves a coefficient unchanged. The second moment still needs to decay over the skipped steps.

\paragraph{Per-coefficient moments.}
For an active SH coefficient $x$ last updated at $a$, we use
\begin{equation}
\begin{aligned}
v_t &= \beta_2^{\Delta+1}v_a+(1-\beta_2)g_t^2,\\
x_t &= x_a-\frac{\eta_t g_t}{\sqrt{v_t/(1-\beta_2^t)}+\epsilon}.
\end{aligned}
\label{eq:lazyv}
\end{equation}
In exact arithmetic, delaying decay gives the same second moment as applying it on every skipped step. For a fixed nonzero gradient arriving every $K$ steps, the steady-state update magnitude is approximately $\eta\sqrt{K}$ when $K(1-\beta_2)\ll1$ (Appendix~\ref{sec:supp_updates}). With a shared 4-byte timestamp, the geometry, opacity and SH states total $80+8+192+4=284$ bytes per Gaussian in FP32.

\paragraph{Stochastic rounding.}
Using BF16 for SH moments reduces the total to $188$ bytes. At $v=1$, rounding $\beta_2 v=0.999$ to the nearest BF16 value returns $1$. Repeating the step can stall decay~\cite{pajak2026higs}. We use stochastic rounding~\cite{gupta2015deep,pajak2026higs} when storing a moment. For a nonnegative FP32 value $x$ between adjacent finite BF16 values $l$ and $h$, we store
\begin{equation}
\operatorname{SR}(x)=
\begin{cases}
h & \text{with probability }(x-l)/(h-l),\\
l & \text{otherwise}.
\end{cases}
\label{eq:srbf16}
\end{equation}
Thus $\mathbb E[\operatorname{SR}(x)\mid x]=x$. Skipped steps incur no intermediate rounding. Appendix~\ref{sec:supp_updates} gives the bit implementation.

\paragraph{Pooled moments.}
We also pair equilibrium geometry with SHrank's single FP32 second moment per Gaussian~\cite{goel2026shrank}. For a single viewing direction, the SH gradient is an outer product. Its mean square over the active channels equals the mean square of the three DC gradients (Appendix~\ref{sec:supp_updates}). We use this scalar in the second-moment update in Eq.~\eqref{eq:lazyv} and share the denominator across coefficients. For multiple cameras, we compute the mean square over all active channels. This variant, \method{}+SHrank, stores $80+8+4+4=96$ bytes per Gaussian.

\paragraph{One training step.}
The same sequence of operations applies to all three appearance variants. Our implementation uses standard PyTorch operations and requires no custom optimizer kernels.
\begin{tcolorbox}[colback=bluetint,colframe=rulegray,boxrule=0.45pt,arc=1pt,left=4pt,right=4pt,top=4pt,bottom=4pt]
\small
\textbf{\sffamily\method{} at step $t$}\par
\begin{enumerate}[leftmargin=1.35em,topsep=3pt,itemsep=2pt,parsep=0pt]
\item Render from the stored geometry $z$ and compute gradients. Collect the active row indices.
\item For each active row, read the last update $a$ and compute $\Delta=t-1-a$.
\item Decay both geometric moments over $\Delta$ steps. Incorporate the current gradient and update $z$ using Eqs.~\eqref{eq:catchup} and~\eqref{eq:zstep}.
\item Update active SH coefficients with Eq.~\eqref{eq:lazyv}, using the chosen storage rule. Set the shared timestamp to $t$ after both sparse updates.
\item Apply dense Adam to opacity on all rows.
\end{enumerate}
\end{tcolorbox}

\section{Experiments}
\label{sec:exp}

We ask how rendering from equilibrium coordinates affects image quality, which gains come from changing geometry alone, and when faster updates reduce the cost of training. We separate full training runs from measurements of individual optimizer steps.

\begin{table*}[t]
\centering\footnotesize
\caption{\textbf{Reconstruction quality and cost across 15 scenes.} Each scene has equal weight within its group. Time and step denote end-to-end seconds and late-stage optimizer milliseconds, respectively. Peak is allocated GPU memory in GiB. $\Delta N$ is the relative change in final primitive count from dense Adam. The maximum is over absolute changes. PSNR is in dB. Tables~\ref{tab:supp_3dgs} and~\ref{tab:supp_2dgs} give individual results.}
\label{tab:public15}
\setlength{\tabcolsep}{3.8pt}
\begin{tabular*}{\textwidth}{@{\extracolsep{\fill}}lrrrrrrrrrr@{}}
\toprule
& \multicolumn{7}{c}{\textbf{11 public 3DGS scenes}} & \multicolumn{3}{c}{\textbf{4 aerial 2DGS scenes}}\\
\cmidrule(lr){2-8}\cmidrule(l){9-11}
Optimizer & PSNR$\uparrow$ & SSIM$\uparrow$ & Time$\downarrow$ & Step$\downarrow$ & Peak$\downarrow$ & $\Delta N$ & Max $|\Delta N|$ & PSNR$\uparrow$ & SSIM$\uparrow$ & Peak$\downarrow$ \\
\midrule
Dense Adam & 28.135 & .8727 & 1024 & 12.81 & 3.49 & --- & --- & 23.178 & .7856 & 3.80 \\
SelectiveAdam & 28.038 & .8709 & 846 & 6.19 & 3.49 & $-1.9\%$ & 10.7\% & 22.575 & .7747 & 3.73 \\
HiGS-Lazy (FP32) & 28.080 & .8724 & 928 & 8.73 & 3.57 & $+0.4\%$ & \best{1.1\%} & 23.188 & .7857 & 4.96 \\
\textcolor{cobalt}{\textbf{\method{} FP32}} & \best{28.180} & \best{.8737} & \best{844} & \best{5.20} & 3.04 & $-0.3\%$ & 4.7\% & 23.318 & .7896 & 3.65 \\
\textcolor{cobalt}{\textbf{\method{} SR-BF16}} & 28.126 & .8734 & 846 & 5.34 & \best{2.81} & $-0.7\%$ & 4.7\% & \best{23.339} & \best{.7898} & \best{3.15} \\
\bottomrule
\end{tabular*}
\end{table*}

\subsection{Experimental protocol}
\label{sec:setup}
\paragraph{Scenes.}
We trained the original 3DGS model~\cite{kerbl20233dgs} for 30,000 steps on seven Mip-NeRF 360 scenes~\cite{barron2022mipnerf360}, two Tanks and Temples scenes~\cite{knapitsch2017tanks} and two Deep Blending scenes~\cite{hedman2018deep}, with one seed each. The aerial 2DGS benchmark~\cite{huang20242dgs} includes SMBU from GauU-Scene V2~\cite{xiong2024gauuscenev2} and scenes B, C and D from UAVLight~\cite{du2026uavlight}. We used three seeds for SMBU, C and D and one for B. SMBU uses 6M surfels, 37 optimized channels and 736 training and 93 test views. UAVLight uses 3.5M surfels with 61 channels.

For the large-scale experiments, we trained on SMBU without scene partitioning. The 3DGS runs use LiDAR initialization with 725 training and 104 test views. The 2DGS runs start from 199,000 structure-from-motion (SfM) points without LiDAR and use the 736/93 split.

\paragraph{Hardware and memory.}
We ran the main benchmarks in PyTorch 2.0.1 with CUDA 11.8 on a modified RTX~4090 with 48\,GB of memory. We report peak tensor allocation (\texttt{max\_memory\_allocated}) in GiB. We imposed a 24\,GiB cap in Tables~\ref{tab:oneshot}B and~\ref{tab:supp_b2} by setting the allocator fraction to $24.0/47.99$. In panels A and C of Table~\ref{tab:oneshot}, the 24 and 32\,GiB thresholds are reference values for uncapped runs. These measurements do not establish whether the full process would fit on a stock GPU.

\paragraph{Controlled comparisons.}
We matched initialization, view order, densification settings and learning rates within each comparison. \method{} uses the infinite-horizon tail described in Sec.~\ref{sec:active}. We tested dense Adam with \texttt{foreach}, fused and chunked updates, SelectiveAdam~\cite{mallick2024taming,ye2025gsplat}, AdamW-GS~\cite{ding2026decouple} and 8-bit Adam~\cite{dettmers2022bit8}. For Frugal-GS~\cite{jeong2026frugalgs}, fixing the view order isolates its optimizer and omits its image reordering strategy.

Our HiGS~\cite{pajak2026higs} and SHrank~\cite{goel2026shrank} comparisons measure PyTorch implementations of their update rules. HiGS-Lazy uses FP32 state. HiGS-BF16-SR uses FP32 parameters and stochastically rounded BF16 moments. SHrank keeps geometry dense and pools SH moments. The timings exclude the original implementations' specialized CUDA kernels. We ran timing measurements on an otherwise idle GPU.

\subsection{Does the coordinate change preserve quality?}
\label{sec:robustness}
Across the 15 scenes, \method{} FP32 used less peak memory than dense Adam on every scene, improved PSNR on 12 and improved SSIM on 14 (Table~\ref{tab:public15}). The mean paired PSNR difference was $+0.070$\,dB (Wilcoxon signed-rank test over scenes, $p=0.0084$). We use scenes as the unit of comparison because views of the same scene share a trained model. Table~\ref{tab:supp_counts} also reports results for 558 cameras and 910 seed--view pairs.

\paragraph{Public 3DGS scenes.}
The clearest gain was in training cost. Mean time fell from 1,024 to 844\,s, with shorter runs on nine scenes. Two scenes took longer, by 175\,s on \texttt{playroom} and 125\,s on \texttt{counter}. The mean PSNR difference was small ($+0.045$\,dB, $p=0.067$). SR-BF16 used the least memory in this comparison but lost $0.14$--$0.15$\,dB relative to dense Adam on \texttt{bonsai} and \texttt{kitchen}.

\paragraph{Aerial 2DGS scenes.}
The mean FP32 gain was $0.140$\,dB. SMBU contributed the largest difference ($+0.416$\,dB), with smaller gains on UAVLight B, C and D ($+0.050$, $+0.035$ and $+0.058$\,dB). SelectiveAdam lost $0.60$\,dB on average, including $1.28$\,dB on SMBU.

\paragraph{Comparison with pooled SH moments.}
On a five-scene subset (Table~\ref{tab:supp_rebuttal3dgs}), \method{}+SHrank improved PSNR and SSIM over SHrank in all five scenes. Mean PSNR rose from 26.731 to 26.797\,dB. On this subset of smaller scenes, SHrank was faster on average (625 versus 635\,s). Both methods used about 2.6\,GiB. Our PyTorch implementation of HiGS-BF16-SR took 770\,s and averaged 26.699\,dB.

\begin{table}[t]
\centering\small
\renewcommand{\arraystretch}{1.03}
\caption{\textbf{Geometry and appearance ablations on SMBU.} Means over three seeds with 6M surfels. $N$ is the final count in millions, step is optimizer time in ms and peak is allocated memory in GiB. This model optimizes 37 channels. Its optimizer state per surfel is 296\,B for dense Adam, 192\,B for \method{} FP32 and 138\,B for SR-BF16. $^\dagger$Occlusion skipping disabled. $^\ast$Separate timing pass.}
\label{tab:ablation}
\setlength{\tabcolsep}{2.6pt}
\resizebox{\columnwidth}{!}{%
\begin{tabular}{@{}lrrrrr@{}}
\toprule
Update rule & PSNR & SSIM & $N$ & Step & Peak \\
\midrule
Dense Adam & 21.932 & .7233 & 5.88 & 21.21 & 4.24 \\
$z$ + dense SH & 22.270 & .7333 & 5.72 & 16.28 & 5.02 \\
\midrule
Dense geom. + lazy $v$ & 22.127 & .7270 & 5.92 & 6.07 & 4.03 \\
\oursrow \method{} FP32 & \second{22.348} & \second{.7352} & 5.72 & 4.21$^\ast$ & 3.89 \\
\oursrow \method{} SR-BF16 & \best{22.413} & \best{.7373} & 5.74 & 4.25$^\ast$ & 3.35 \\
\midrule
SHrank$^\dagger$ & 21.928 & .7256 & 5.90 & 5.17 & 3.12 \\
\oursrow \method{}+SHrank$^\dagger$ & 22.098 & .7280 & 5.75 & \best{3.44} & \second{3.07} \\
\midrule
SelectiveAdam & 20.652 & .6851 & 5.80 & 5.04 & 4.45 \\
Frugal-GS & 20.997 & .6986 & 5.98 & 6.64 & 4.30 \\
AdamW-GS & 20.921 & .6877 & 5.14 & \second{3.67} & 3.93 \\
8-bit Dense & 21.361 & .6817 & 4.90 & 42.34 & \best{2.74} \\
HiGS-Lazy & 22.023 & .7252 & 5.90 & 10.89 & 5.85 \\
HiGS-BF16-SR & 22.156 & .7293 & 5.88 & 8.87 & 3.42 \\
\midrule
Post-Lazy & 21.702 & .7096 & 6.00 & 7.88 & 6.00 \\
IsoAdam & 20.798 & .6961 & 5.99 & 7.99 & 5.26 \\
ZOHAdam & 21.463 & .6944 & 5.66 & 6.44 & 4.97 \\
\bottomrule
\end{tabular}}
\end{table}

\begin{figure*}[t]
\centering
\includegraphics[width=0.98\textwidth]{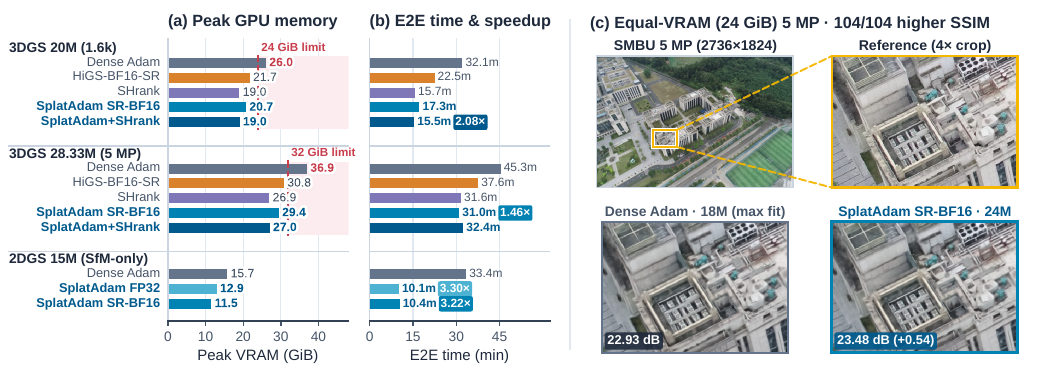}
\caption{\textbf{Single-GPU training on SMBU.} (a)~Peak allocated memory on a modified 48\,GB RTX~4090. The 24 and 32\,GiB lines are reference thresholds. (b)~Training times for three workloads. The labels give speedups over dense Adam within each workload. (c)~With the allocator capped at 24\,GiB, the largest tested models had 18M Gaussians for dense Adam and 24M for \method{} SR-BF16. The latter improved PSNR by $0.048$\,dB over full images and by $0.54$\,dB on the rooftop crop.}
\label{fig:teaser}
\end{figure*}

\subsection{How much does geometry contribute?}
\label{sec:ablation}
\begin{table*}[t]
\centering\small
\caption{\textbf{Training on one modified 48\,GB RTX~4090 without scene partitioning.} $N$ is measured in millions. PSNR and Med.\ give mean and median test-view PSNR in dB. Time measures end-to-end training, step measures the optimizer alone, and peak is allocated memory. Only B enforces a memory cap.}
\label{tab:oneshot}
\footnotesize
\setlength{\tabcolsep}{4pt}
\begin{tabular*}{\textwidth}{@{\extracolsep{\fill}}lrrrrrrr@{}}
\toprule
Optimizer & $N$ & PSNR$\uparrow$ & Med.$\uparrow$ & SSIM$\uparrow$ & Time (s)$\downarrow$ & Step (ms)$\downarrow$ & Peak (GiB)$\downarrow$ \\
\midrule
\multicolumn{8}{@{}l}{\textbf{A.}\quad Official 3DGS, $1600\times1066$, 20M Gaussians, 10k steps, separate DC and higher-order SH tensors} \\
\midrule
Dense Adam (\texttt{foreach}) & 20.00 & 23.517 & \second{23.983} & .8127 & 1925.5 & 112.41 & 26.03 \\
Dense Adam (\texttt{fused=True}) & 20.00 & 23.521 & \best{24.016} & .8127 & 2782.3 & 188.78 & 26.03 \\
HiGS-Lazy (FP32) & 20.00 & 23.511 & 23.919 & .8125 & 1321.0 & 60.06 & 30.09 \\
Frugal-GS & 20.00 & 23.44 & 23.83 & \best{.8139} & 1227 & 48.5 & 26.3 \\
SelectiveAdam & 20.00 & 23.21 & 23.24 & .8111 & 1119 & 39.3 & 26.5 \\
HiGS-BF16-SR & 20.00 & 23.501 & 23.938 & .8125 & 1349.1 & 63.90 & 21.71 \\
SHrank & 20.00 & 23.475 & 23.940 & .8117 & \second{944.1} & \second{19.40} & \best{18.95} \\
\textcolor{cobalt}{\textbf{\method{}+SHrank}} & 20.00 & 23.464 & 23.913 & .8115 & \best{927.1} & \best{17.15} & \second{19.03} \\
\textcolor{cobalt}{\textbf{\method{} FP32}} & 20.00 & \best{23.523} & 23.978 & .8128 & 1028.8 & 25.46 & 22.53 \\
\textcolor{cobalt}{\textbf{\method{} SR-BF16}} & 20.00 & \best{23.523} & 23.980 & \second{.8129} & 1035.8 & 28.40 & 20.74 \\
\midrule
\multicolumn{8}{@{}l}{\textbf{B.}\quad 3DGS, $2736\times1824$, unified SH tensor, 10k steps, largest models tested under a 24\,GiB allocation cap} \\
\midrule
Dense Adam / HiGS-Lazy & 20--24 & --- & --- & --- & --- & --- & \textbf{OOM} \\
Dense Adam (chunked) & 18.00 & 22.655 & 23.223 & .7167 & 1848.7 & 102.96 & 20.46 \\
\textcolor{cobalt}{\textbf{\method{} FP32}} & 21.00 & \second{22.682} & \second{23.259} & \second{.7201} & \second{1831.1} & \best{29.03} & \best{20.10} \\
\textcolor{cobalt}{\textbf{\method{} SR-BF16}} & \best{24.00} & \best{22.703} & \best{23.333} & \best{.7229} & \best{1767.6} & \second{39.73} & 20.74 \\
\midrule
\multicolumn{8}{@{}l}{\textbf{C.}\quad Official 3DGS, $2736\times1824$, all 28.33M LiDAR points, 10k steps} \\
\midrule
Dense Adam (\texttt{foreach}) & 28.33 & \best{22.697} & 23.333 & \best{.7264} & 2720.3 & 140.61 & 36.93 \\
Dense Adam (\texttt{fused=True}) & 28.33 & \second{22.691} & 23.333 & \second{.7263} & 3951.5 & 264.95 & 36.93 \\
HiGS-Lazy (FP32) & 28.33 & 22.681 & 23.273 & .7262 & 2165.9 & 86.82 & 37.14 \\
HiGS-BF16-SR & 28.33 & 22.685 & \best{23.361} & .7262 & 2253.9 & 93.74 & 30.81 \\
SHrank & 28.33 & 22.642 & 23.217 & .7254 & 1897.1 & \second{27.95} & \best{26.91} \\
\textcolor{cobalt}{\textbf{\method{}+SHrank}} & 28.33 & 22.638 & 23.251 & .7252 & 1944.8 & \best{25.20} & \second{27.01} \\
\textcolor{cobalt}{\textbf{\method{} FP32}} & 28.33 & 22.682 & 23.284 & \second{.7263} & \second{1889.0} & 36.65 & 31.97 \\
\textcolor{cobalt}{\textbf{\method{} SR-BF16}} & 28.33 & 22.686 & \second{23.350} & .7262 & \best{1860.3} & 38.56 & 29.44 \\
\midrule
\multicolumn{8}{@{}l}{\textbf{D.}\quad Compact-gradient 2DGS, 199k SfM points to 15M surfels, 15k steps, no LiDAR} \\
\midrule
Dense Adam (chunked) & 15.00 & 22.179 & 22.423 & .7539 & 2004.3 & 106.60 & 15.75 \\
SelectiveAdam & 15.00 & 22.237 & 22.618 & .7571 & 747.9 & 21.03 & 15.56 \\
HiGS-Lazy (FP32) & 15.00 & 22.050 & 22.046 & .7516 & 803.2 & 29.66 & 24.37 \\
\textcolor{cobalt}{\textbf{\method{} FP32}} & 15.00 & \second{22.312} & \second{22.677} & \best{.7598} & \best{606.9} & \best{14.48} & \second{12.92} \\
\textcolor{cobalt}{\textbf{\method{} SR-BF16}} & 15.00 & \best{22.321} & \best{22.713} & \best{.7598} & \second{623.4} & \second{15.38} & \best{11.51} \\
\bottomrule
\end{tabular*}
\end{table*}

\begin{figure*}[t]
\centering
\includegraphics[width=0.96\textwidth]{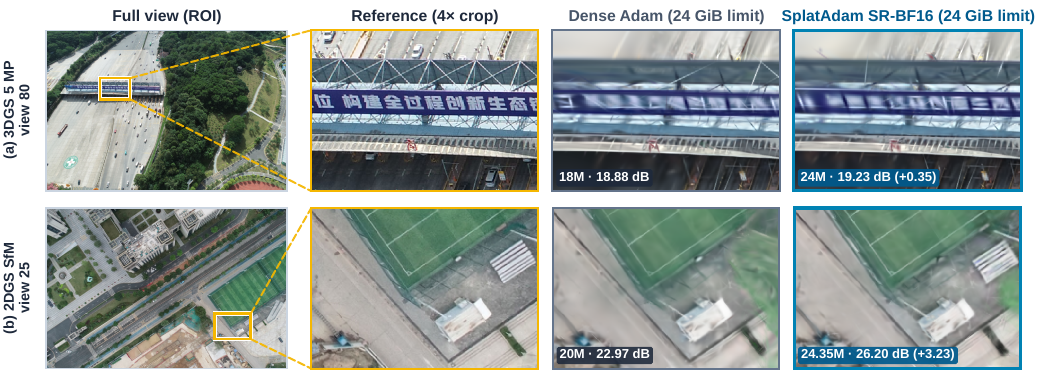}
\caption{\textbf{Crops at 4$\times$ magnification under a 24\,GiB allocation cap.} We selected regions using Sobel gradients. In the top row, the 24M \method{} SR-BF16 model achieves $0.35$\,dB higher PSNR on the toll-plaza crop than the 18M dense Adam model (Table~\ref{tab:oneshot}B, view~80). In the bottom row, the 24.35M \method{} SR-BF16 model recovers sharper bleachers ($3.23$\,dB higher PSNR on crop) than the 20M dense Adam model (Table~\ref{tab:supp_b2}, view~25). Additional views appear in Fig.~\ref{fig:supp_crops}.}
\label{fig:crops}
\end{figure*}

Changing geometry and appearance together makes their effects difficult to separate. We therefore held the SH rule fixed in two comparisons on SMBU (Table~\ref{tab:ablation}, Fig.~\ref{fig:mechanisms}a).

\paragraph{Geometry alone.}
With dense SH updates, replacing dense geometry with $z$ increased mean PSNR by $0.338$\,dB and reduced optimizer time from 21.21 to 16.28\,ms. Peak memory rose from 4.24 to 5.02\,GiB. With per-coefficient SH second moments, switching to $z$ improved PSNR in all three seeds ($+0.221$\,dB on average) and reduced step time from 6.07 to 4.21\,ms. Together, these comparisons separate the geometric effect on quality from the memory savings of the SH update.

\paragraph{Pooling and precision.}
With SHrank pooling, switching to $z$ and deferring pooled second-moment decay improved mean PSNR by $0.170$\,dB and reduced step time from 5.17 to 3.44\,ms. Per-coefficient FP32 moments yielded $0.250$\,dB higher mean PSNR than pooling with the same geometry update. This gap was concentrated in one seed ($0.70$\,dB for seed 42 and $0.02$\,dB for each of seeds 43 and 44). Across the configurations in Table~\ref{tab:supp_smbu_paired}, standard deviations ranged from $0.13$ to $0.30$\,dB. The $0.065$\,dB difference between SR-BF16 and FP32 is small relative to this variation.

\paragraph{Alternative sparse updates.}
Post-Lazy applies deferred geometric motion after backpropagation. It lost $0.230$\,dB on SMBU relative to dense Adam and increased the final primitive count by up to $19.3\%$ on the public scenes. Two other ways of changing momentum after a gap, IsoAdam and ZOHAdam (Appendix~\ref{sec:supp_updates}), also reduced mean PSNR on SMBU. Table~\ref{tab:supp_extra} gives additional controls on two densely observed scenes.

\begin{figure*}[t]
\centering
\includegraphics[width=0.95\textwidth]{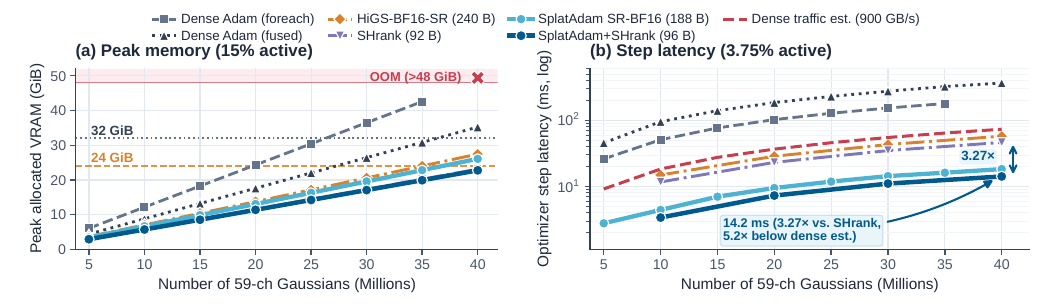}
\caption{\textbf{Isolated optimizer steps with 5M--40M Gaussians.}
(a)~With 15\% active, dense Adam (\texttt{foreach}) ran out of memory at 40M. \method{}+SHrank used 3.58\,GiB of state and peaked at 22.77\,GiB.
(b)~With 3.75\% active, the median step at 40M took 14.18\,ms for \method{}+SHrank and 46.34\,ms for our PyTorch SHrank implementation. The dense traffic line is an estimate assuming 900\,GB/s.}
\label{fig:scaling}
\end{figure*}

\paragraph{Skipping occluded rows.}
For SMBU we optionally skip visible candidates with zero position, scale and opacity gradients. Across 8,000 steps, no skipped row had a nonzero rotation or SH gradient. In a 300-step FP32 replay with resets and pruning, outputs agreed to within $2.4\times10^{-7}$ with and without skipping. On compact-gradient 2DGS the step time changed little (4.21 to 4.12\,ms). On public 3DGS scenes the check also included the DC gradient and skipped 13--63\% of frustum rows.

\subsection{What fits on a single GPU?}
\label{sec:oneshot}
Table~\ref{tab:oneshot} and Fig.~\ref{fig:teaser} separate experiments with a fixed primitive count from a comparison at a fixed memory budget.

\paragraph{Fixed count, varying resolution and size.}
At 20M Gaussians, dense Adam used 26.03\,GiB. Both per-coefficient variants of \method{} reached 23.523\,dB at less than 23\,GiB (panel A). At 28.33M Gaussians and 5\,MP (panel C), SR-BF16 reduced peak allocation from 36.93 to 29.44\,GiB and training time from 2,720 to 1,860\,s relative to dense Adam with \texttt{foreach}. PSNR fell from 22.697 to 22.686\,dB. Pooling saved another 2.43\,GiB at a further cost of 0.048\,dB. Despite its faster optimizer steps, \method{}+SHrank took longer to train than SHrank at this size (1,945 versus 1,897\,s).

\paragraph{Fixed budget, varying count.}
Under a 24\,GiB allocation cap (panel B), the largest models we successfully tested contained 18M Gaussians with chunked dense Adam, 21M with FP32 and 24M with SR-BF16; both \method{} runs finished faster than the 18M dense Adam model. The 24M model improved SSIM over the 18M model on all 104 test views. Mean full-image PSNR rose by $0.048$\,dB. The crops in Figs.~\ref{fig:teaser} and~\ref{fig:crops} show where the additional primitives can help. The comparison changes both optimizer and model capacity.

\paragraph{Training without LiDAR.}
With compact gradients and SfM initialization (panel D), FP32 trained a 15M-surfel model in 607\,s, compared with 2,004\,s for chunked dense Adam and 748\,s for SelectiveAdam. This corresponds to $3.30\times$ and $1.23\times$ speedups, respectively. SR-BF16 used the least memory (11.51\,GiB) and reached 22.321\,dB.

\subsection{When does sparsity reduce step time?}
\label{sec:scaling}
We varied the active fraction at matched model sizes, timing the optimizer in isolation (Fig.~\ref{fig:scaling}, Tables~\ref{tab:supp_scale20} and~\ref{tab:supp_scale05}). SHrank and \method{}+SHrank use the same pooling rule. Only the latter updates geometry sparsely. Across 10M--40M Gaussians, its speedup over PyTorch SHrank rose from $1.44$--$1.61\times$ at 15\% active to $3.16$--$3.45\times$ at 3.75\% active. Rasterization and other training costs are outside this measurement.

\paragraph{When does the advantage reverse?}
At 15\% activity, \method{}+SHrank and SHrank took 41.62 and 60.08\,ms per step at 40M Gaussians. At 3.75\% active, the corresponding times were 14.18 and 46.34\,ms ($3.27\times$). Reducing the number of active rows by a factor of four thus cut the time for the sparse geometry variant by about two thirds. At smaller sizes, dense geometry can be cheaper. On the five public scenes in Table~\ref{tab:supp_rebuttal3dgs}, the mean late-stage step took 3.01\,ms with \method{}+SHrank and 2.70\,ms with SHrank.

\paragraph{Framework portability.}
We tested the standalone optimizer in 3DGS, 2DGS and \texttt{gsplat} on \texttt{truck} for 7,000 steps (Table~\ref{tab:supp_portability}). All three variants reduced time and peak allocation in each framework. Quality varied across implementations. For example, \method{}+SHrank lost 0.128\,dB in 2DGS and gained 0.036\,dB in \texttt{gsplat} relative to the corresponding dense Adam runs.

On Pinggu, a second aerial scene with 10.85M Gaussians, mean visibility was 1.178\%. With \texttt{gsplat} in packed mode, 1,000 fine-tuning steps took 24.46\,s with \method{}+SHrank and 48.60\,s with fused dense Adam. Peak allocated memory fell from 13.49 to 9.69\,GiB. Both reached 22.325\,dB to three decimal places (Table~\ref{tab:supp_pinggu}).

\Needspace{8\baselineskip}
\section{Discussion and Conclusion}
\label{sec:conclusion}

Under zero gradients, Adam's momentum produces a predictable displacement. \method{} stores the predicted endpoint and revises it when a new gradient arrives. The renderer can test visibility directly, even after a long gap between observations. This choice can change the training trajectory. On SMBU, the configurations using equilibrium geometry achieved higher mean PSNR with each SH rule we tested. Applying the same prediction to opacity can trigger premature pruning after a reset.

\paragraph{From optimizer steps to training time.}
On Pinggu, the $12.0\times$ speedup in optimizer steps over fused dense Adam translated to a $1.99\times$ speedup in the fine-tuning loop with \method{}+SHrank (Table~\ref{tab:supp_pinggu}). Across 11 public scenes, \method{} FP32 reduced mean late-stage optimizer time from 12.81 to 5.20\,ms per step and mean training time by 17.6\%. Rasterization and dense operations limit the overall speedup. The original 3DGS rasterizer also allocates about 0.179\,GiB of SH gradients per million primitives. Compact gradients or fused SH kernels~\cite{goel2026shrank} could reduce this cost.

\paragraph{Capacity and reconstruction quality.}
Under a 24\,GiB allocation cap, SR-BF16 trained 24.35M surfels and FP32 trained 24.06M. Dense Adam exhausted the budget at 21.85M (Table~\ref{tab:supp_b2}). Lowering the densification threshold to reach these sizes also produced near-camera artifacts in oblique views across optimizers (Fig.~\ref{fig:supp_crops}). The value of extra capacity depends on where densification places the new primitives.

When most Gaussians are visible, gathering and scattering rows can cost more than a dense update. The advantage of equilibrium coordinates grows as the active fraction falls. Even in a very large scene, the renderer can test visibility for the next view while the optimizer leaves all inactive geometry untouched.

\clearpage
\bibliographystyle{ieeenat_fullname}
\bibliography{references}

\clearpage
\appendix
\section{Supplementary Material}
\label{sec:supp}

\subsection{Results by scene and unit of analysis}
\label{sec:supp_tables}
Tables~\ref{tab:supp_3dgs} and~\ref{tab:supp_2dgs} report results for individual 3DGS and 2DGS scenes. Tables~\ref{tab:supp_rebuttal3dgs} and~\ref{tab:supp_extra} compare additional optimizers on selected public scenes. Table~\ref{tab:supp_counts} summarizes the results by scene, camera, and seed--view pair. Table~\ref{tab:supp_smbu_paired} reports PSNR for each of the three SMBU seeds and the corresponding paired tests.

\begin{table*}[!t]
\centering\small
\caption{\textbf{Public 3DGS results by scene and dataset.} All runs use 30k steps, 59 channels and a modified 48\,GB RTX~4090. T\&T, DB and Mip denote Tanks and Temples, Deep Blending and Mip-NeRF 360. The final column gives the fraction of frustum rows skipped by the zero-gradient check in (a) and the final primitive count for dense Adam in (b).}
\label{tab:supp_3dgs}
\setlength{\tabcolsep}{9pt}
\renewcommand{\arraystretch}{1.05}
\resizebox{\textwidth}{!}{%
\begin{tabular}{@{}lccccccr@{}}
\toprule
\multicolumn{8}{@{}l}{\textbf{(a) PSNR (dB) / SSIM}} \\
Scene & Dense Adam & SelectiveAdam & HiGS-Lazy & Post-Lazy & \method{} FP32 & \method{} SR-BF16 & Skipped \\
\midrule
\texttt{truck} (T\&T) & 25.346 / .8824 & 25.270 / .8814 & 25.310 / .8819 & 25.292 / .8816 & \second{25.398} / \second{.8837} & \best{25.429} / \best{.8839} & 41.0\% \\
\texttt{train} (T\&T) & 21.934 / .8154 & \second{22.004} / .8147 & 21.858 / .8144 & 21.790 / .8154 & 21.905 / \second{.8174} & \best{22.023} / \best{.8181} & 62.8\% \\
\texttt{playroom} (DB) & \second{30.047} / .9084 & 29.702 / .9073 & 30.025 / .9079 & 29.865 / .9063 & \best{30.101} / \best{.9096} & 30.009 / \second{.9087} & 13.2\% \\
\texttt{drjohnson} (DB) & 29.054 / .9014 & 29.080 / \best{.9036} & 29.088 / .9016 & 28.708 / .8959 & \second{29.193} / .9026 & \best{29.271} / \second{.9032} & 22.5\% \\
\texttt{bonsai} (Mip) & \second{32.220} / .9423 & 32.172 / .9423 & 32.196 / .9419 & 32.076 / .9421 & \best{32.315} / \best{.9430} & 32.084 / \second{.9426} & 19.7\% \\
\texttt{garden} (Mip) & 27.300 / .8642 & 27.229 / .8618 & 27.262 / .8638 & 27.226 / .8624 & \best{27.350} / \best{.8657} & \second{27.321} / \second{.8653} & 19.9\% \\
\texttt{kitchen} (Mip) & \second{31.332} / \second{.9283} & 31.186 / .9277 & 30.923 / .9267 & 31.102 / .9277 & \best{31.488} / \best{.9289} & 31.178 / \second{.9283} & 17.4\% \\
\texttt{room} (Mip) & \best{31.576} / \second{.9211} & 31.243 / .9185 & 31.482 / .9204 & 31.147 / .9184 & \second{31.504} / \best{.9213} & 31.456 / .9210 & 13.6\% \\
\texttt{counter} (Mip) & 29.025 / .9090 & 28.977 / .9085 & 29.029 / .9089 & 28.983 / .9086 & \best{29.043} / \best{.9096} & \second{29.041} / \second{.9095} & 24.6\% \\
\texttt{bicycle} (Mip) & 25.133 / .7578 & 25.123 / .7520 & \second{25.144} / .7581 & 25.089 / .7550 & \best{25.175} / \best{.7605} & 25.079 / \second{.7588} & 15.9\% \\
\texttt{stump} (Mip) & \second{26.513} / \second{.7691} & 26.431 / .7624 & \best{26.561} / \best{.7704} & 26.397 / .7639 & 26.501 / .7679 & 26.497 / .7680 & 16.3\% \\
\midrule
T\&T mean & 23.640 / .8489 & 23.637 / .8481 & 23.584 / .8481 & --- & \second{23.652} / \second{.8505} & \best{23.726} / \best{.8510} & --- \\
DB mean & 29.550 / .9049 & 29.391 / .9054 & 29.556 / .9047 & --- & \best{29.647} / \best{.9061} & \second{29.640} / \second{.9060} & --- \\
Mip mean & \second{29.014} / .8703 & 28.908 / .8676 & 28.942 / .8700 & --- & \best{29.054} / \best{.8710} & 28.951 / \second{.8705} & --- \\
\midrule
\textbf{Mean (11/11)} & \second{28.135} / .8727 & 28.038 / .8709 & 28.080 / .8724 & 27.970 / .8707 & \best{28.180} / \best{.8737} & 28.126 / \second{.8734} & 24.3\% \\
\midrule
\multicolumn{8}{@{}l}{\textbf{(b) End-to-end time (s) / peak allocated memory (GiB)}} \\
Scene & Dense Adam & SelectiveAdam & HiGS-Lazy & Post-Lazy & \method{} FP32 & \method{} SR-BF16 & Dense $N$ \\
\midrule
\texttt{truck} (T\&T) & 891 / 3.49 & 655 / 3.31 & 721 / 3.52 & 800 / 3.81 & \second{582} / \second{2.99} & \best{559} / \best{2.76} & 2.59M \\
\texttt{train} (T\&T) & 546 / 1.66 & 549 / 1.73 & 595 / 1.69 & 669 / 1.72 & \second{499} / \second{1.45} & \best{452} / \best{1.36} & 1.11M \\
\texttt{playroom} (DB) & 997 / 3.27 & \best{768} / 3.04 & \second{860} / 3.50 & 885 / 4.01 & 1172 / \second{2.79} & 1171 / \best{2.60} & 2.33M \\
\texttt{drjohnson} (DB) & 1320 / 5.16 & \second{1032} / 5.31 & 1100 / 5.18 & 1122 / 5.48 & \best{1009} / \second{4.49} & 1178 / \best{4.18} & 3.52M \\
\texttt{bonsai} (Mip) & 839 / 1.87 & 750 / 2.03 & 810 / 1.90 & 881 / 2.15 & \best{702} / \second{1.58} & \second{710} / \best{1.47} & 1.24M \\
\texttt{garden} (Mip) & 1325 / 5.31 & 1087 / 5.42 & 1208 / 5.34 & 1170 / 5.36 & \second{945} / \second{4.61} & \best{921} / \best{4.25} & 3.96M \\
\texttt{kitchen} (Mip) & 1152 / 2.74 & \second{1098} / 2.69 & 1330 / 2.80 & 1286 / 3.01 & 1101 / \second{2.53} & \best{1029} / \best{2.34} & 1.82M \\
\texttt{room} (Mip) & 1007 / 2.39 & \best{769} / 2.21 & 800 / 2.41 & 882 / 2.87 & 798 / \second{2.07} & \second{791} / \best{1.92} & 1.56M \\
\texttt{counter} (Mip) & \best{813} / 1.92 & \second{896} / 1.87 & 932 / 1.95 & 987 / 2.23 & 938 / \second{1.70} & 913 / \best{1.59} & 1.19M \\
\texttt{bicycle} (Mip) & 1294 / 5.37 & 991 / 5.48 & 1047 / 5.40 & 1053 / 5.45 & \best{863} / \second{4.64} & \second{892} / \best{4.26} & 3.90M \\
\texttt{stump} (Mip) & 1084 / 5.26 & 708 / 5.36 & 802 / 5.53 & 800 / 5.60 & \best{672} / \second{4.56} & \second{694} / \best{4.21} & 3.96M \\
\midrule
T\&T mean & 718 / 2.57 & 602 / 2.52 & 658 / 2.60 & --- & \second{541} / \second{2.22} & \best{505} / \best{2.06} & --- \\
DB mean & 1158 / 4.21 & \best{900} / 4.18 & \second{980} / 4.34 & --- & 1091 / \second{3.64} & 1175 / \best{3.39} & --- \\
Mip mean & 1074 / 3.55 & 900 / 3.58 & 990 / 3.62 & --- & \second{860} / \second{3.10} & \best{850} / \best{2.86} & --- \\
\midrule
\textbf{Mean (11/11)} & 1024 / 3.49 & \second{846} / 3.49 & 928 / 3.57 & 958 / 3.79 & \best{844} / \second{3.04} & \second{846} / \best{2.81} & --- \\
\bottomrule
\end{tabular}}
\end{table*}

\begin{table*}[!t]
\centering\small
\caption{\textbf{Per-scene aerial 2DGS results (4 scenes, 220 unique cameras / 572 paired seed--view records).} Each cell reports PSNR / SSIM / peak allocated memory (GiB). SMBU optimizes 37 channels (3 xyz, 2 scale, 4 quat, 1 opacity, 27 deg-2 SH; 296\,B Dense state) plus $1^\ast$ frozen \texttt{solar\_feats} placeholder (38 model-allocated); UAVLight optimizes all 61 channels ($37{+}24$). We averaged the results for SMBU and UAVLight scenes C and D over seeds 42, 43, and 44; for UAVLight scene B, we used seed 42.}
\label{tab:supp_2dgs}
\resizebox{\textwidth}{!}{%
\begin{tabular}{@{}lcccccc@{}}
\toprule
Scene (Surfels / Ch / Seeds) & Dense Adam & SelectiveAdam & Post-Lazy (Abl.) & HiGS-Lazy (FP32) & \method{} FP32 & \method{} SR-BF16 \\
\midrule
SMBU\_v21 (6M / 37+1$^\ast$ch / 3s) & 21.932 / .7233 / 4.24 & 20.652 / .6851 / 4.45 & 21.702 / .7096 / 6.00 & 22.023 / .7252 / 5.85 & \second{22.348} / \second{.7352} / \second{3.89} & \best{22.413} / \best{.7373} / \best{3.35} \\
UAVLight D (3.5M / 61ch / 3s) & 22.763 / .7861 / 3.70 & 22.237 / .7827 / 3.76 & 22.540 / .7781 / 4.66 & 22.761 / .7856 / 4.67 & \second{22.821} / \best{.7874} / \second{3.60} & \best{22.837} / \second{.7863} / \best{3.15} \\
UAVLight C (3.5M / 61ch / 3s) & 22.955 / .8107 / 3.59 & 22.344 / .8042 / \second{3.02} & 22.677 / .8013 / 4.67 & 22.928 / .8099 / 4.66 & \best{22.990} / \best{.8123} / 3.49 & \second{22.981} / \second{.8122} / \best{3.00} \\
UAVLight B (3.5M / 61ch / 1s) & 25.063 / .8225 / 3.68 & 25.068 / \best{.8268} / 3.68 & 24.578 / .8077 / 4.67 & 25.040 / .8223 / 4.67 & \second{25.113} / \second{.8234} / \second{3.62} & \best{25.125} / \second{.8233} / \best{3.11} \\
\midrule
\textbf{Macro Mean (4/4)} & 23.178 / .7856 / 3.80 & 22.575 / .7747 / 3.73 & 22.875 / .7742 / 5.00 & 23.188 / .7857 / 4.96 & \second{23.318} / \second{.7896} / \second{3.65} & \best{23.339} / \best{.7898} / \best{3.15} \\
\bottomrule
\end{tabular}}
\end{table*}

\begin{table*}[t]
\centering\small
\caption{\textbf{Five-scene public 3DGS comparison with PyTorch implementations of HiGS-BF16-SR (240\,B) and SHrank (92\,B).} Each cell reports PSNR / SSIM / end-to-end training time (s) / peak allocated memory (GiB). On all five scenes, \method{}+SHrank achieved higher PSNR and SSIM than both SHrank and HiGS-BF16-SR.}
\label{tab:supp_rebuttal3dgs}
\resizebox{\textwidth}{!}{%
\begin{tabular}{@{}lccccc@{}}
\toprule
Scene (Suite) & Dense Adam (472\,B) & HiGS-BF16-SR (240\,B)~\cite{pajak2026higs} & SHrank (92\,B)~\cite{goel2026shrank} & \method{}+SHrank (96\,B) & \method{} FP32 (284\,B) \\
\midrule
\texttt{truck} (T\&T) & 25.346 / .8824 / 891\,s / 3.49 & 25.291 / .8821 / 706\,s / 2.94 & 25.318 / .8816 / \best{517\,s} / \second{2.58} & \second{25.352} / \second{.8828} / \second{525\,s} / \best{2.55} & \best{25.398} / \best{.8837} / 582\,s / 2.99 \\
\texttt{train} (T\&T) & 21.934 / .8154 / 546\,s / 1.66 & 21.919 / .8152 / 549\,s / 1.42 & \second{21.957} / .8160 / \best{402\,s} / \best{1.26} & \best{22.023} / \best{.8174} / \second{426\,s} / \best{1.26} & 21.905 / \best{.8174} / 499\,s / 1.45 \\
\texttt{bonsai} (Mip) & \second{32.220} / \second{.9423} / 839\,s / 1.87 & 32.126 / .9420 / 711\,s / 1.60 & 32.091 / .9419 / \best{618\,s} / \second{1.41} & 32.174 / \second{.9423} / \second{642\,s} / \best{1.37} & \best{32.315} / \best{.9430} / 702\,s / 1.58 \\
\texttt{drjohnson} (DB) & 29.054 / .9014 / 1320\,s / 5.16 & 29.051 / .9013 / 964\,s / 4.39 & 29.132 / .9014 / \second{858\,s} / \best{3.88} & \best{29.263} / \best{.9033} / \best{857\,s} / \best{3.88} & \second{29.193} / \second{.9026} / 1009\,s / 4.49 \\
\texttt{bicycle} (Mip) & 25.133 / .7578 / 1294\,s / 5.37 & 25.106 / .7570 / 919\,s / 4.50 & 25.156 / .7587 / \second{731\,s} / \second{3.96} & \second{25.174} / \second{.7603} / \best{727\,s} / \best{3.93} & \best{25.175} / \best{.7605} / 863\,s / 4.64 \\
\midrule
\textbf{Mean (5/5)} & 26.737 / .8599 / 978\,s / 3.51 & 26.699 / .8595 / 770\,s / 2.97 & 26.731 / .8599 / \best{625\,s} / \second{2.62} & \second{26.797} / \second{.8612} / \second{635\,s} / \best{2.60} & \best{26.798} / \best{.8614} / 731\,s / 3.03 \\
Late step (ms) & 13.01 & 8.40 & \best{2.70} & \second{3.01} & 4.32 \\
Higher PSNR than SHrank & 2/5 & 1/5 & --- & 5/5 & 4/5 \\
\bottomrule
\end{tabular}}
\end{table*}

\begin{table*}[t]
\centering\small
\caption{\textbf{Additional optimizer controls on \texttt{bonsai} and \texttt{stump}.} Fixed-order Frugal-GS exceeded fused dense Adam by $0.135$ and $0.132$\,dB on these scenes, respectively. On \texttt{bonsai}, AdamW-GS and BF16-RTNE scored $0.47$ and $0.18$\,dB below Dense Adam in Table~\ref{tab:supp_3dgs} ($32.220$\,dB), respectively; relative to the fused baseline in this table ($32.129$\,dB), the gaps were $0.381$ and $0.089$\,dB.}
\label{tab:supp_extra}
\setlength{\tabcolsep}{7pt}
\begin{tabular}{@{}llrrrrr@{}}
\toprule
Scene & Optimizer & PSNR & SSIM & $N$\,(M) & Opt\,(ms) & VRAM\,(GiB) \\
\midrule
\multirow{6}{*}{\texttt{bonsai}}
 & Dense Adam (\texttt{fused}) & 32.129 & .9423 & 1.24 & 14.26 & 1.87 \\
 & Frugal-GS (fixed order)~\cite{jeong2026frugalgs} & 32.264 & \best{.9434} & 1.20 & \best{3.23} & 1.82 \\
 & AdamW-GS~\cite{ding2026decouple} & 31.748 & .9316 & 1.29 & 3.60 & 1.95 \\
 & 8-bit Dense~\cite{dettmers2022bit8} & 32.226 & .9425 & 1.24 & 15.69 & 1.90 \\
 & BF16-RTNE (ablation) & 32.040 & .9422 & 1.23 & 5.39 & \best{1.52} \\
 & \cellcolor{rowtint}\method{} FP32 & \cellcolor{rowtint}\best{32.315} & \cellcolor{rowtint}\second{.9430} & \cellcolor{rowtint}1.19 & \cellcolor{rowtint}\second{3.40} & \cellcolor{rowtint}\second{1.58} \\
\midrule
\multirow{4}{*}{\texttt{stump}}
 & Dense Adam (\texttt{fused}) & 26.503 & .7678 & 3.97 & 42.85 & \second{5.26} \\
 & Frugal-GS (fixed order)~\cite{jeong2026frugalgs} & \best{26.635} & \best{.7725} & 3.97 & 9.15 & 5.33 \\
 & AdamW-GS~\cite{ding2026decouple} & \second{26.513} & \second{.7684} & 3.95 & \second{8.18} & 5.33 \\
 & \cellcolor{rowtint}\method{} FP32 & \cellcolor{rowtint}26.501 & \cellcolor{rowtint}.7679 & \cellcolor{rowtint}3.97 & \cellcolor{rowtint}\best{4.53} & \cellcolor{rowtint}\best{4.56} \\
\bottomrule
\end{tabular}
\end{table*}

\begin{table*}[t]
\centering\small
\caption{\textbf{2DGS memory stress test under a 24\,GiB allocation limit (59-ch, 199k SfM, without LiDAR, 18k steps, $\tau_g{=}0.8{\times}10^{-4}$).} With a target of 25M surfels, \method{} FP32 completed 24.06M ($19.724$\,dB, $980.8$\,s, $2.35\times$ faster than 20M Dense) and SR-BF16 completed 24.35M ($19.710$\,dB, $992.6$\,s, $2.32\times$), whereas Dense Adam and HiGS-Lazy ran out of memory at 21.85M and 15.51M surfels, respectively.}
\label{tab:supp_b2}
\setlength{\tabcolsep}{7pt}
\begin{tabular}{@{}lrrrrrr@{}}
\toprule
Optimizer (Target Cap) & Final $N$ & PSNR & SSIM & E2E\,(s) & Opt\,(ms) & VRAM\,(GiB) \\
\midrule
Dense Adam (20M, tested) & 20.00M & 18.893 & .6251 & 2301.5 & 105.34 & 21.09 \\
Dense Adam (25M) & \textbf{OOM} (21.85M) & --- & --- & --- & --- & 22.57 \\
HiGS-Lazy (25M) & \textbf{OOM} (15.51M) & --- & --- & --- & --- & 23.67 \\
\oursrow \method{} FP32 (25M) & 24.06M & \best{19.724} & \best{.6569} & \best{980.8} & \best{17.90} & 21.76 \\
\oursrow \method{} SR-BF16 (25M) & \best{24.35M} & \second{19.710} & \second{.6564} & \second{992.6} & \second{19.30} & \best{19.75} \\
\method{} SR-BF16 (30M) & \textbf{OOM} (30.00M) & --- & --- & --- & --- & 21.76 \\
\bottomrule
\end{tabular}
\end{table*}

\begin{table*}[t]
\centering\small
\caption{\textbf{Results by scene, camera, and seed--view pair across all 15 scenes (\method{} FP32 vs.\ Dense Adam).} We matched views across methods by camera ID. Scene-level rows weight each scene equally; camera-level rows average paired differences over seeds for each camera first; seed--view rows pool all paired observations (reported descriptively alongside scene summaries because views in one scene share a trained model).}
\label{tab:supp_counts}
\setlength{\tabcolsep}{7pt}
\begin{tabular}{@{}lrrrrrr@{}}
\toprule
Group / Aggregation Unit & Cams & Seeds & Pairs & $\Delta$PSNR & Higher & Wilcoxon $p$ \\
\midrule
11 Public 3DGS (scene mean) & 338 & 1 & 11 & $+0.045$\,dB & 8/11 & $6.7{\times}10^{-2}$ \\
11 Public 3DGS (unique cams) & 338 & 1 & 338 & $+0.046$\,dB & 199/338 & $7.8{\times}10^{-4}$ \\
\midrule
SMBU\_v21 (2DGS) & 93 & 3 & 279 & $+0.416$\,dB & 182/279 & $2.9{\times}10^{-10}$ \\
UAVLight D (2DGS) & 38 & 3 & 114 & $+0.058$\,dB & 76/114 & $5.4{\times}10^{-4}$ \\
UAVLight C (2DGS) & 45 & 3 & 135 & $+0.035$\,dB & 79/135 & $5.0{\times}10^{-2}$ \\
UAVLight B (2DGS) & 44 & 1 & 44 & $+0.050$\,dB & 29/44 & $9.9{\times}10^{-2}$ \\
4 Aerial 2DGS (scene mean) & 220 & 1--3 & 4 & $+0.140$\,dB & 4/4 & --- \\
\midrule
\oursrow \textbf{All 15 scenes (equal-weight)} & 558 & 1--3 & 15 & $+0.070$\,dB & 12/15 & $8.4{\times}10^{-3}$ \\
\oursrow \textbf{All 558 unique cameras} & 558 & 1--3 & 558 & $+0.108$\,dB & 357/558 & $6.5{\times}10^{-12}$ \\
\oursrow \textbf{All 910 paired seed--views} & 558 & 1--3 & 910 & $+0.159$\,dB & 565/910 & $1.2{\times}10^{-15}$ \\
\bottomrule
\end{tabular}
\end{table*}

\begin{table*}[t]
\centering\small
\caption{\textbf{PSNR for each of three seeds on SMBU (Table~\ref{tab:ablation}).} Each $p$-value comes from a Wilcoxon signed-rank test on 279 paired PSNR differences (93 views $\times$ 3 seeds). The last column identifies the reference method for each comparison.}
\label{tab:supp_smbu_paired}
\setlength{\tabcolsep}{7pt}
\begin{tabular}{@{}lccr@{}}
\toprule
Method & Seeds 42 / 43 / 44 (dB) & Mean $\pm$ Std & 279 Seed--View $p$ (Ref.) \\
\midrule
Dense Geom + Dense SH & 21.78 / 22.27 / 21.74 & $21.932\pm0.297$ & --- \\
$z$-Geom + Dense SH & 22.46 / 22.24 / 22.12 & $22.270\pm0.173$ & $4.3{\times}10^{-12}$ (vs.\ Dense) \\
Dense Geom + Lazy-$v$ & 22.08 / 22.28 / 22.03 & $22.127\pm0.134$ & --- \\
\oursrow \method{} FP32 & 22.54 / 22.34 / 22.16 & $22.348\pm0.192$ & $2.5{\times}10^{-3}$ (vs.\ D+Lazy) \\
\oursrow \method{} SR-BF16 & 22.60 / 22.36 / 22.28 & $22.413\pm0.164$ & $1.2{\times}10^{-15}$ (vs.\ Dense) \\
SHrank (PyTorch)$^\dagger$ & 21.74 / 22.03 / 22.02 & $21.928\pm0.162$ & --- \\
\oursrow \method{}+SHrank$^\dagger$ & 21.84 / 22.32 / 22.14 & $22.098\pm0.239$ & $1.4{\times}10^{-9}$ (vs.\ SHrank) \\
HiGS-BF16-SR (PyTorch) & 22.10 / 22.43 / 21.94 & $22.156\pm0.246$ & $3.2{\times}10^{-8}$ (FP32 $>$ HiGS) \\
\bottomrule
\end{tabular}
\end{table*}

\subsection{Zero drift and the endpoint of training}
\label{sec:supp_math}

\paragraph{Equivalence for prescribed gradients.}
Consider one unconstrained coordinate with no resets, initialized with $z_0=x_0$ and $m_0=v_0=0$. Use exact arithmetic, $\epsilon=0$ and the same gradients and learning rates in both updates. Write $q_t=m_t/\sqrt{v_t}$ with $0/0=0$. Equations~\eqref{eq:potential} and~\eqref{eq:zstep} give the increment
\begin{equation}
z_t-z_{t-1}=-\eta_t b_t q_t+F_{t-1}q_{t-1}-F_t q_t .
\end{equation}
For $g_t=0$, the increment vanishes because $q_t=r q_{t-1}$. Skipping such steps and decaying the moments on reactivation via Eq.~\eqref{eq:catchup} therefore leaves the result unchanged. Summing over $t$ cancels the intermediate terms and gives
\begin{equation}
z_T=x_0-\sum_{t=1}^T\eta_t b_t q_t-F_Tq_T=x_T-F_Tq_T.
\end{equation}
Hence $F_T=0$ guarantees equality at $T$ for any prescribed gradient sequence. Intermediate iterates can differ even under these assumptions.

\paragraph{Continuing the schedule beyond training.}
For $\eta_{t+1}=\gamma\eta_t$, set $F_t=\eta_t\gamma\tilde G_t$. The backward recurrence becomes $\tilde G_{t-1}=r(b_t+\gamma\tilde G_t)$. Since $b_t\to1$, the limiting value is $r/(1-r\gamma)$ for $r\gamma<1$. We initialize the backward pass with this tail and tabulate $\phi_t=b_t+\gamma\tilde G_t$ on the CPU. The multiplier in Eq.~\eqref{eq:zstep} is then $\eta_t\phi_t$. Constant learning rates use $\gamma=1$. Stopping training at $T$ leaves the offset $-F_Tq_T$ in the idealized replay. With $\epsilon>0$, the denominator also changes the zero-gradient decay of the ratio, so the identity need not be exact.

\paragraph{Two observations in 20 steps.}
Let $f(x)=x^2/2$, $x_0=1$, $\eta_t=0.1$, $\epsilon=0$, $F_{20}=0$, and use the moment decay rates in Sec.~\ref{sec:decomp}. We observe the loss at steps 1 and 12 only. The first gradient is 1. Dense Adam moves from $x_1=0.900000$ to $x_{11}=0.564344$, while $z_1=\dots=z_{11}=0.469667$. Replaying $g_{12}=x_{11}$ in both updates gives $z_{20}=x_{20}=0.333918$. Evaluating the gradient at $z_{11}$ gives $z_{20}=0.350604$. The difference comes entirely from the second observation.

\paragraph{Checking the schedule in the framework adapters.}
We replayed synthetic gradients on 32 rows in the 3DGS and 2DGS adapters ($\epsilon=0$, seed 12345). Of 260 iterations, three simulated densification steps and the last iteration made no update, leaving 256 effective learning rates. With this explicit finite schedule, the maximum absolute position errors relative to FP64 dense Adam were $3.01\times10^{-7}$ and $6.05\times10^{-7}$, respectively. With the default exponential tail, $F_{256}=0.003356$ and both errors were about $0.0105$. Subtracting the predicted offset reduced them to $1.36\times10^{-6}$ and $1.48\times10^{-6}$. This comparison holds gradients fixed throughout.

\subsection{Appearance updates and alternative geometry rules}
\label{sec:supp_updates}
\paragraph{SH step scaling and Uns\"old pooling.}
If an SH coefficient receives a steady gradient $g$ once every $K$ steps, Eq.~\eqref{eq:lazyv} yields steady state $v^\star {=} \frac{1-\beta_2}{1-\beta_2^K} g^2 \approx g^2/K$ for $K(1{-}\beta_2) \ll 1$, producing step magnitude $\eta|g|/\sqrt{v^\star} \approx \eta\sqrt{K}$ without storing first moment $m$. In a single view, each primitive has one viewing direction $\mathbf{d}$, so its SH gradient $G {=} Y(\mathbf{d})g_c^\top$ is an outer product of rank at most one. By Uns\"old's theorem, $\sum_{k=0}^{(L+1)^2-1} Y_k(\mathbf{d})^2 = \frac{(L+1)^2}{4\pi}$, so $\frac{1}{3(L+1)^2}\|G\|_F^2 = \frac{1}{12\pi}\|g_c\|_2^2 = \operatorname{mean}(g_{\text{dc}}^2)$ for every SH degree $L \in \{0,1,2,3\}$. Updating a single FP32 scalar $\bar{v}$ from $g_{\text{dc}}$ matches dense SHrank to $4.8{\times}10^{-7}$; for multi-camera batches where $G$ has higher rank, our library provides an \texttt{exact\_active} path computing the mean square across active SH coefficients.

\paragraph{Formulas for internal sparse geometric ablations.}
To evaluate alternatives that leave inactive rows fixed (Table~\ref{tab:ablation}), we tested two sparse updates on active rows ($\Delta {=} t {-} 1 {-} a \ge 0$): \emph{IsoAdam} couples momentum decay to the square root of second-moment decay via $m_t {=} \beta_1 \beta_2^{\Delta/2} m_a + (1{-}\beta_1)g_t$, $v_t {=} \beta_2^{\Delta+1} v_a + (1{-}\beta_2)g_t^2$; \emph{ZOHAdam} applies zero-order-hold momentum integration $m_t {=} \beta_1^{\Delta+1} m_a + (1{-}\beta_1^{\Delta+1})g_t$ with the same $v_t$. Both take a standard bias-corrected Adam step at $t$, yet scored $20.798$ and $21.463$\,dB on SMBU.

\paragraph{Implementing BF16 stochastic rounding.}
For a nonnegative FP32 moment $x$ bracketed by finite BF16 values, let $B$ be its integer bit pattern and $\rho=B\bmod 2^{16}$. Draw $u$ uniformly from $\{0,\ldots,2^{16}-1\}$, add it to $B$ and clear the lower 16 bits. Reinterpreting the result as FP32 gives a BF16-representable number. A carry into bit 16 occurs with probability $\rho/2^{16}$, which equals $(x-l)/(h-l)$ in Eq.~\eqref{eq:srbf16}. Exactly representable inputs have $\rho=0$ and remain unchanged~\cite{gupta2015deep,pajak2026higs}.

\subsection{2DGS memory stress test and additional views}
\label{sec:supp_b2}
\begin{figure*}[t]
\centering
\includegraphics[width=\textwidth]{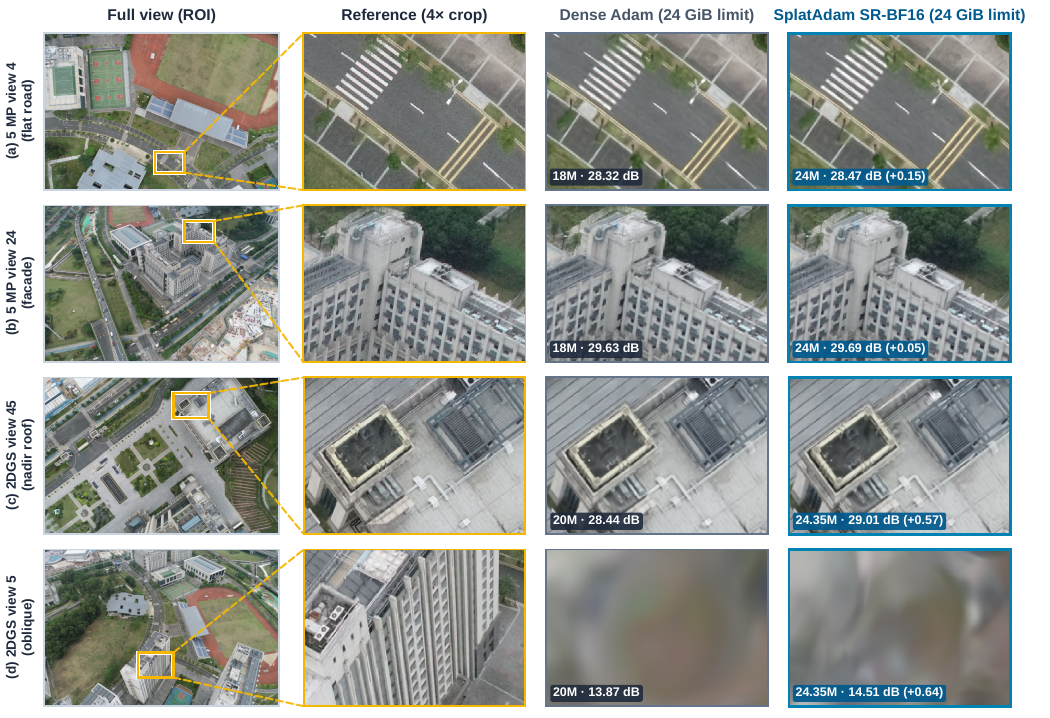}
\caption{\textbf{Additional views and oblique-view artifacts.} Rows~1--2 (Table~\ref{tab:oneshot}B, 5\,MP): flat road (\texttt{view 4}) and uniform facade (\texttt{view 24}) appear nearly identical between 18M Dense Adam and 24M \method{} SR-BF16. Row~3 (Table~\ref{tab:supp_b2}, \texttt{view 45}): in the nadir view, the rooftop louvers appear sharper with 24.35M \method{} SR-BF16, and PSNR for this crop is $0.57$\,dB higher than with 20M Dense Adam. Row~4 (Table~\ref{tab:supp_b2}, \texttt{view 5}, oblique view): lowering the SfM-only densification threshold to $0.8{\times}10^{-4}$ produces artifacts close to the camera for \emph{both} Dense Adam and \method{}.}
\label{fig:supp_crops}
\end{figure*}

We used the same allocator settings for all runs in Table~\ref{tab:supp_b2} (garbage collection threshold $0.8$, maximum split size $512$\,MB) and called \texttt{empty\_cache()} before refinement. Figure~\ref{fig:supp_crops} shows additional views from the 24\,GiB runs, including the artifacts discussed in Sec.~\ref{sec:conclusion}.

\subsection{Scaling measurements for 5M to 40M Gaussians}
\label{sec:supp_scale}
Tables~\ref{tab:supp_scale20} and~\ref{tab:supp_scale05} give the measurements behind Fig.~\ref{fig:scaling}. The active fraction equals the visible fraction times the fraction of visible rows retained after occlusion filtering.

\begin{table*}[t]
\centering\small
\caption{\textbf{Optimizer step time and peak memory with 15\% of rows active ($\text{vis}{=}20\%$, $\text{occ}{=}25\%$, 5M--40M Gaussians).} Entries report median step time (ms) / peak allocated memory (GiB) on a 48\,GB modified RTX~4090; persistent optimizer state at 40M (GiB) is listed in the footer.}
\label{tab:supp_scale20}
\resizebox{\textwidth}{!}{%
\begin{tabular}{@{}rcccccc@{}}
\toprule
$N$ & Dense Adam (\texttt{foreach}, 472\,B) & Dense Adam (\texttt{fused}, 472\,B) & HiGS-BF16-SR (240\,B) & SHrank (92\,B) & \method{} SR-BF16 (188\,B) & \method{}+SHrank (96\,B) \\
\midrule
5M & 25.16\,ms / 6.08\,GiB & 45.59\,ms / 4.41\,GiB & 13.82\,ms / 3.71\,GiB & 6.80\,ms / \best{2.89\,GiB} & 6.11\,ms / 3.47\,GiB & \best{4.13\,ms} / \second{2.93\,GiB} \\
10M & 50.93\,ms / 12.16\,GiB & 94.99\,ms / 8.81\,GiB & 28.30\,ms / 7.05\,GiB & 14.40\,ms / \second{5.78\,GiB} & 12.81\,ms / 6.66\,GiB & \best{8.97\,ms} / \best{5.73\,GiB} \\
15M & 76.75\,ms / 18.24\,GiB & 139.19\,ms / 13.21\,GiB & 42.59\,ms / 10.40\,GiB & 22.08\,ms / \second{8.67\,GiB} & 19.85\,ms / 9.86\,GiB & \best{13.94\,ms} / \best{8.54\,GiB} \\
20M & 102.51\,ms / 24.33\,GiB & 184.45\,ms / 17.62\,GiB & 57.56\,ms / 13.75\,GiB & 29.83\,ms / \second{11.56\,GiB} & 27.67\,ms / 13.06\,GiB & \best{19.22\,ms} / \best{11.39\,GiB} \\
25M & 128.09\,ms / 30.41\,GiB & 228.71\,ms / 22.02\,GiB & 72.98\,ms / 17.16\,GiB & 37.63\,ms / \second{14.44\,GiB} & 35.31\,ms / 16.30\,GiB & \best{25.11\,ms} / \best{14.23\,GiB} \\
30M & 153.57\,ms / 36.49\,GiB & 275.52\,ms / 26.43\,GiB & 88.01\,ms / 20.59\,GiB & 44.88\,ms / \second{17.33\,GiB} & 42.52\,ms / 19.56\,GiB & \best{30.21\,ms} / \best{17.08\,GiB} \\
35M & 179.53\,ms / 42.56\,GiB & 324.26\,ms / 30.83\,GiB & 102.81\,ms / 24.02\,GiB & 52.48\,ms / \second{20.22\,GiB} & 50.96\,ms / 22.82\,GiB & \best{36.24\,ms} / \best{19.92\,GiB} \\
40M & \textbf{OOM} ($>48$\,GiB) & 366.61\,ms / 35.23\,GiB & 117.91\,ms / 27.45\,GiB & 60.08\,ms / \second{23.11\,GiB} & 58.60\,ms / 26.08\,GiB & \best{41.62\,ms} / \best{22.77\,GiB} \\
\midrule
40M state & 17.58\,GiB (OOM) & 17.58\,GiB & 8.94\,GiB & \best{3.43\,GiB} & 7.00\,GiB & \second{3.58\,GiB} \\
\bottomrule
\end{tabular}}
\end{table*}

\begin{table*}[t]
\centering\small
\caption{\textbf{Optimizer step time and peak memory with 3.75\% of rows active ($\text{vis}{=}5\%$, $\text{occ}{=}25\%$, selected 10M--40M scales), with a reference estimate for a dense update.} Intermediate scales (5M, 15M, 25M, 35M) appear in Fig.~\ref{fig:scaling}b. The traffic estimate assumes $900$\,GB/s (decimal SI) reading $(p,g,m,v)$ and writing $(p,m,v)$ in one fused pass ($7{\times}236$\,B/Gaussian). Measured memory is in binary GiB.}
\label{tab:supp_scale05}
\resizebox{\textwidth}{!}{%
\begin{tabular}{@{}rccccccc@{}}
\toprule
$N$ & Dense Adam (\texttt{fused}) & Dense Traffic Est. & HiGS-BF16-SR (240\,B) & SHrank (92\,B) & \method{} FP32 (284\,B) & \method{} SR-BF16 (188\,B) & \method{}+SHrank (96\,B) \\
\midrule
10M & 95.49\,ms / 8.80\,GiB & 18.4\,ms & 14.92\,ms / 6.98\,GiB & 11.70\,ms / \second{5.69\,GiB} & \second{4.32\,ms} / 7.33\,GiB & 4.42\,ms / 6.50\,GiB & \best{3.39\,ms} / \best{5.50\,GiB} \\
20M & 185.47\,ms / 17.60\,GiB & 36.7\,ms & 28.64\,ms / 13.65\,GiB & 23.15\,ms / \second{11.39\,GiB} & \second{9.19\,ms} / 14.49\,GiB & 9.48\,ms / 12.74\,GiB & \best{7.29\,ms} / \best{10.92\,GiB} \\
30M & 275.51\,ms / 26.39\,GiB & 55.1\,ms & 43.07\,ms / 20.30\,GiB & 34.91\,ms / \second{17.08\,GiB} & \second{13.25\,ms} / 21.62\,GiB & 14.36\,ms / 18.98\,GiB & \best{11.06\,ms} / \best{16.34\,GiB} \\
40M & 366.74\,ms / 35.18\,GiB & 73.4\,ms & 57.54\,ms / 26.95\,GiB & 46.34\,ms / \second{22.76\,GiB} & \second{17.84\,ms} / 28.76\,GiB & 18.32\,ms / 25.21\,GiB & \best{14.18\,ms} / \best{21.79\,GiB} \\
\bottomrule
\end{tabular}}
\end{table*}

\subsection{Framework integration}
\label{sec:supp_portability}
We tested the standalone PyTorch package separately on \texttt{truck} and Pinggu (Tables~\ref{tab:supp_portability} and~\ref{tab:supp_pinggu}). The 3DGS and 2DGS adapters each add two lines and replace one line in \texttt{train.py}. For \texttt{gsplat} v1.5.3, the standard patch changes $+4/{-}6$ lines. Alternative patches support sparse gradients ($+8/{-}19$) or checkpoint resumption ($+87/{-}19$).

\begin{table*}[t]
\centering\small
\caption{\textbf{Standalone PyTorch optimizer integration on the \texttt{truck} scene (7,000 steps, densification, pruning, and opacity resets enabled).} For 3DGS and 2DGS, we report end-to-end wall-clock time; for \texttt{gsplat}, we time only the training loop with \texttt{packed=False}. Each cell reports PSNR (dB) / time (s) / median optimizer step time over the final 1,000 steps (ms) / peak allocated memory (GiB).}
\label{tab:supp_portability}
\resizebox{\textwidth}{!}{%
\begin{tabular}{@{}lcccc@{}}
\toprule
Framework (Entrypoint, Diff, Ch) & Native Dense Adam & \method{} FP32 & \method{} SR-BF16 & \method{}+SHrank \\
\midrule
Graphdeco 3DGS (\texttt{train.py}, $+3/{-}1$, 59\,ch) & 24.017 / 179.2\,s / 7.68\,ms / 4.77 & 23.925 / 166.7\,s / 3.51\,ms / 4.47 & 23.894 / 167.1\,s / 3.74\,ms / 4.33 & 23.966 / 162.4\,s / 2.52\,ms / 4.18 \\
Official 2DGS (\texttt{train.py}, $+3/{-}1$, 58\,ch) & 23.844 / 212.3\,s / 4.57\,ms / 1.85 & 23.776 / 200.6\,s / 2.30\,ms / 1.66 & 23.803 / 200.5\,s / 2.45\,ms / 1.56 & 23.716 / 196.2\,s / 1.91\,ms / 1.47 \\
\texttt{gsplat v1.5.3} (\texttt{simple\_trainer.py}, $+4/{-}6$, 59\,ch) & 23.845 / 118.6\,s / 10.39\,ms / 3.03 & 23.874 / 105.8\,s / 6.32\,ms / 2.70 & 23.892 / 105.9\,s / 6.75\,ms / 2.35 & 23.881 / 100.1\,s / 4.85\,ms / 2.01 \\
\bottomrule
\end{tabular}}
\end{table*}

\begin{table*}[t]
\centering\small
\caption{\textbf{Fine-tuning 10.85M Gaussians on Pinggu in \texttt{gsplat v1.5.3} (\texttt{packed=True}, \texttt{sparse\_grad=False}, PyTorch 2.4.1+cu121).} Fixed-count 1,000-step fine-tuning from a shared checkpoint (50 test views, mean visibility $1.178\%$; loop time excludes image disk loading and validation). Relative to fused dense Adam, \method{}+SHrank achieved a $1.99\times$ loop speedup and used $28.2\%$ less peak memory at matched PSNR.}
\label{tab:supp_pinggu}
\resizebox{0.88\textwidth}{!}{%
\begin{tabular}{@{}lrrrrrrr@{}}
\toprule
Optimizer & State (B/G) & State (GiB) & Peak Alloc (GiB) & Opt Step (ms) & Train Loop (s) & Val PSNR (dB) & Val SSIM \\
\midrule
Dense Adam (default) & 472 & 4.77 & 14.62 & 48.20 & 70.79 & 22.3247 & .7665 \\
Dense Adam (\texttt{fused=True}) & 472 & 4.77 & 13.49 & 26.56 & 48.60 & 22.3247 & .7665 \\
\oursrow \method{} FP32 & 284 & 2.87 & 11.59 & \best{2.07} & \best{24.38} & 22.3249 & .7667 \\
\oursrow \method{} SR-BF16 & 188 & 1.90 & \second{10.62} & 2.24 & \second{24.46} & 22.3249 & .7667 \\
\oursrow \method{}+SHrank & \best{96} & \best{0.97} & \best{9.69} & \second{2.21} & \second{24.46} & 22.3251 & .7667 \\
\bottomrule
\end{tabular}}
\end{table*}

\end{document}